\documentclass[10pt,twocolumn,letterpaper]{article}

\usepackage[pagenumbers]{cvpr} %

\usepackage{currfile} %
\usepackage{caption} %

\usepackage{xspace}
\usepackage{booktabs}
\usepackage{multirow}
\usepackage{amsmath,amssymb}
\newcommand{\method}{PhotoDAgger\xspace}  %
\newcommand{\cell}[1]{(#1)}
\newcommand{\navhard}{NAVSIM navhard\xspace}
\newcommand{\hugsim}{HUGSIM\xspace}
\newcommand{\epdms}{EPDMS\xspace}
\usepackage{pifont}
\newcommand{\cmark}{\ding{51}}
\newcommand{\xmark}{\ding{55}}

\newcommand{\suppref}[1]{supp.\ Sec.~\ref*{S-#1}}
\newcommand{\suppsecref}[1]{Sec.~\ref*{S-#1}}
\newcommand{\mainref}[1]{\ref*{M-#1}}
\usepackage{tikz}
\usetikzlibrary{arrows.meta,fit,positioning,calc,shapes.geometric,decorations.pathreplacing}
\definecolor{trainblue}{RGB}{31,119,180}
\definecolor{transorange}{RGB}{230,126,34}

\newcommand{\nMBcRc}{0.431}   \newcommand{\nMBcNavSii}{52.3}
\newcommand{\nMBcRcSe}{0.006} \newcommand{\nMBcNavSe}{1.0}  \newcommand{\nMBcNavSiiSe}{0.9}
\newcommand{\nMGpRc}{0.434}   \newcommand{\nMGpNavSii}{54.4}
\newcommand{\nMGpRcSe}{0.016} \newcommand{\nMGpNavSe}{0.6}  \newcommand{\nMGpNavSiiSe}{0.4}
\newcommand{\nMRapRc}{0.415}  \newcommand{\nMRapNavSii}{54.7}
\newcommand{\nMRapRcSe}{0.003}
\newcommand{\nMRapNavSe}{0.5} \newcommand{\nMRapNavSiiSe}{0.4}
\newcommand{\nMSimHug}{0.184}  \newcommand{\nMSimRc}{0.361}  \newcommand{\nMSimNav}{1.9}  \newcommand{\nMSimNavSii}{12.2}
\newcommand{\nMBcHugSe}{0.007} \newcommand{\nMGpHugSe}{0.018} \newcommand{\nMRapHugSe}{0.004}
\newcommand{\nMUniHug}{0.335}  \newcommand{\nMUniHugSe}{0.008} \newcommand{\nMUniRc}{0.441} \newcommand{\nMUniRcSe}{0.007}
\newcommand{\nMUniNav}{44.8}   \newcommand{\nMUniNavSe}{0.6}   \newcommand{\nMUniNavSii}{57.4} \newcommand{\nMUniNavSiiSe}{0.6}
\newcommand{\nMUniTHug}{0.382} \newcommand{\nMUniTHugSe}{0.005} \newcommand{\nMUniTRc}{0.513} \newcommand{\nMUniTRcSe}{0.007}
\newcommand{\nMUniTNav}{41.9}  \newcommand{\nMUniTNavSe}{0.4}  \newcommand{\nMUniTNavSii}{54.6} \newcommand{\nMUniTNavSiiSe}{0.2}
\newcommand{\nAdUniHug}{0.349} \newcommand{\nAdUniNav}{46.2} \newcommand{\nAdUniTHug}{0.350} \newcommand{\nAdUniTNav}{38.1}
\newcommand{\nMTchHug}{0.337}  \newcommand{\nMTchHugSe}{0.008} \newcommand{\nMTchRc}{0.416} \newcommand{\nMTchRcSe}{0.009}
\newcommand{\nMTchNav}{41.8}   \newcommand{\nMTchNavSe}{0.3}   \newcommand{\nMTchNavSii}{53.5} \newcommand{\nMTchNavSiiSe}{0.4}
\newcommand{\nMTchTHug}{0.372} \newcommand{\nMTchTHugSe}{0.020} \newcommand{\nMTchTRc}{0.472} \newcommand{\nMTchTRcSe}{0.017}
\newcommand{\nMTchTNav}{37.7}  \newcommand{\nMTchTNavSe}{1.1}  \newcommand{\nMTchTNavSii}{52.4} \newcommand{\nMTchTNavSiiSe}{0.8}
\newcommand{\nMTokHug}{0.334}  \newcommand{\nMTokHugSe}{0.014} \newcommand{\nMTokRc}{0.426} \newcommand{\nMTokRcSe}{0.013}
\newcommand{\nMTokNav}{45.0}   \newcommand{\nMTokNavSe}{0.6}   \newcommand{\nMTokNavSii}{56.5} \newcommand{\nMTokNavSiiSe}{0.4}
\newcommand{\nMOursHug}{0.408} \newcommand{\nMOursHugSe}{0.005} \newcommand{\nMOursRc}{0.498} \newcommand{\nMOursRcSe}{0.006}
\newcommand{\nMOursNav}{44.8}  \newcommand{\nMOursNavSe}{0.3}  \newcommand{\nMOursNavSii}{56.9} \newcommand{\nMOursNavSiiSe}{0.8}
\newcommand{\dMvsBc}{+0.086}    
\newcommand{\dMvsGp}{+0.088}    
\newcommand{\dMvsRap}{+0.098}  
\newcommand{\dMvsUni}{+0.073}  
  \newcommand{\dMUnivsBc}{+0.013}
\newcommand{\nBcHug}{0.224}
\newcommand{\nBcNav}{29.0}
\newcommand{\nGpHug}{0.189}
\newcommand{\nGpNav}{19.6}
\newcommand{\nRapHug}{0.191}
\newcommand{\nRapNav}{26.0}
\newcommand{\nPaperDrivorReg}{0.207}
\newcommand{\nPaperGpDrivorReg}{0.332}
\newcommand{\nPaperDrivorHug}{0.357}     %
\newcommand{\nPaperGpDrivorHug}{0.385}   %
\newcommand{\dPaperGpvsBc}{+0.028}      %
\newcommand{\nPaperDrivorRegNav}{25.5}
\newcommand{\nPaperGpDrivorRegNav}{29.5}
\newcommand{\nPaperDrivorNav}{48.3}
\newcommand{\nPaperGpDrivorNav}{50.1}
\newcommand{\nPaperRapNav}{36.9}
\newcommand{\nScBcHug}{0.322}  \newcommand{\nScBcNav}{42.9}
\newcommand{\nScGpHug}{0.320}  \newcommand{\nScGpNav}{41.7}
\newcommand{\nScRapHug}{0.310}  \newcommand{\nScRapNav}{45.1}
\newcommand{\dScGpvsBc}{\ensuremath{-}0.002}    
\newcommand{\nAblJointHug}{0.337} \newcommand{\nAblJointHugSe}{0.015} \newcommand{\nAblJointRc}{0.408} 
\newcommand{\nAblJointNav}{44.9} \newcommand{\nAblJointNavSe}{0.4}  %
\newcommand{\nAblFunHug}{0.334}   \newcommand{\nAblFunHugSe}{0.005}   \newcommand{\nAblFunRc}{0.424}   
\newcommand{\nAblFunNav}{45.3} \newcommand{\nAblFunNavSe}{0.5}    %
\newcommand{\nAblRegHug}{0.384}   \newcommand{\nAblRegHugSe}{0.004}   \newcommand{\nAblRegRc}{0.477}   
\newcommand{\nAblRegNav}{44.4} \newcommand{\nAblRegNavSe}{0.9}    %
\newcommand{\dAblRegvsNoT}{+0.050}   %
\newcommand{\nAblNavMin}{44.4} \newcommand{\nAblNavMax}{45.3}   %
\newcommand{\nAblNoFunHug}{0.366} \newcommand{\nAblNoFunHugSe}{0.018} \newcommand{\nAblNoFunRc}{0.441} 
\newcommand{\nAblNoFunNav}{44.5} \newcommand{\nAblNoFunNavSe}{0.8}   %
\newcommand{\nAblNoCycHug}{0.374} \newcommand{\nAblNoCycHugSe}{0.009} \newcommand{\nAblNoCycRc}{0.462} 
\newcommand{\nAblNoCycNav}{44.6} \newcommand{\nAblNoCycNavSe}{0.3}   %
\newcommand{\dAblNoFunvsReg}{\ensuremath{-}0.018}  %
\newcommand{\dAblOursvsNoFun}{+0.042}  %
\newcommand{\nLamCyc}{0.1} \newcommand{\nLamFun}{1}  %
\newcommand{\nAblTlogHug}{0.276} \newcommand{\nAblTlogHugSe}{0.010} \newcommand{\nAblTlogRc}{0.332} 
\newcommand{\nAblTlogNav}{43.8} \newcommand{\nAblTlogNavSe}{0.3}   %
\newcommand{\dAblTlogvsNoT}{\ensuremath{-}0.057}  %
\newcommand{\nXtGapRegSh}{4.9}     \newcommand{\nXtGapRegSep}{159}
\newcommand{\nXtGapScSh}{4.2}      \newcommand{\nXtGapScSep}{291}
\newcommand{\nXtFunRegSh}{0.201}   \newcommand{\nXtFunRegSep}{0.274}
\newcommand{\nXtFunScSh}{0.602}    \newcommand{\nXtFunScSep}{0.663}
\newcommand{\nXtHumRegSh}{+0.003}  \newcommand{\nXtHumRegSep}{+0.026}
\newcommand{\nXtHumScSh}{$-$0.018} \newcommand{\nXtHumScSep}{+0.003}
\newcommand{\nXtRsqRegSh}{0.335}   \newcommand{\nXtRsqRegSep}{0.324}
\newcommand{\nXtRsqScSh}{0.283}    \newcommand{\nXtRsqScSep}{0.599}
\newcommand{\nXdRowRegBc}{0.224 & 0.373 & 0.536 & 0.827 & 29.0 & 42.2}
\newcommand{\nXdRowRegSh}{0.296 & 0.437 & 0.616 & 0.909 & 24.0 & 37.4}
\newcommand{\nXdRowRegSep}{0.218 & 0.394 & 0.510 & 0.485 & 21.7 & 37.2}
\newcommand{\nXdRowScBc}{0.322 & 0.431 & 0.665 & 0.959 & 42.9 & 52.3}
\newcommand{\nXdRowScSh}{0.350 & 0.445 & 0.770 & 0.728 & 38.1 & 51.9}
\newcommand{\nXdRowScSep}{0.275 & 0.360 & 0.760 & 0.779 & 43.3 & 55.8}
\newcommand{\dXdReg}{\ensuremath{-}0.078}  \newcommand{\dXdRegSe}{0.006}    
\newcommand{\dXdSc}{\ensuremath{-}0.075}   \newcommand{\dXdScSe}{0.004}      
\newcommand{\dXdRegvsBc}{\ensuremath{-}0.006}  \newcommand{\dXdScvsBc}{\ensuremath{-}0.047}  \newcommand{\dXdScvsBcSe}{0.012}
\newcommand{\dXdScvsBcRc}{\ensuremath{-}0.071}  \newcommand{\dXdScvsBcNc}{+0.095}  \newcommand{\dXdScvsBcComfort}{\ensuremath{-}0.180}
\newcommand{\dXdRegNc}{\ensuremath{-}0.106}    
\newcommand{\dXdScRc}{\ensuremath{-}0.085}   
\newcommand{\nXdComfRegBc}{0.827} \newcommand{\nXdComfRegSh}{0.909} \newcommand{\nXdComfRegSep}{0.485}
\newcommand{\nXdNavRegSh}{24.0}    \newcommand{\nXdNavRegSep}{21.7}
\newcommand{\nXdNavScSh}{38.1}     \newcommand{\nXdNavScSep}{43.3}
\newcommand{\nXdDacRegSh}{0.791}   \newcommand{\nXdDacRegSep}{0.723}   %
\newcommand{\nXdDacScSh}{0.892}    \newcommand{\nXdDacScSep}{0.953}    %
\newcommand{\nXdTfcScSh}{0.373}    \newcommand{\nXdTfcScSep}{0.480}    %
\newcommand{\nXdEpScSh}{0.818}     \newcommand{\nXdEpScSep}{0.719}     %
\newcommand{\dPfRegUni}{+0.056} \newcommand{\dPfRegUniSe}{0.010}  
\newcommand{\dPfRegHum}{+0.020} \newcommand{\dPfRegHumSe}{0.008}  
\newcommand{\dPfRegTch}{+0.073} \newcommand{\dPfRegTchSe}{0.005}  
\newcommand{\dPfScUni}{+0.047}  \newcommand{\dPfScUniSe}{0.013}   
\newcommand{\dPfScHum}{+0.074}  \newcommand{\dPfScHumSe}{0.020}    
\newcommand{\dPfScTch}{+0.076}  \newcommand{\dPfScTchSe}{0.002}    
\newcommand{\dPfScUniRc}{+0.072} \newcommand{\dPfScUniNc}{\ensuremath{-}0.001} \newcommand{\dPfScUniDac}{+0.005}
\newcommand{\dPfScHumNc}{+0.030}
\newcommand{\dHsRegUni}{+0.058 & +0.057 & +0.027}
\newcommand{\dHsRegHum}{+0.016 & +0.016 & +0.035}
\newcommand{\dHsRegTch}{+0.060 & +0.061 & +0.008}
\newcommand{\dHsScUni}{\dPfScUniRc & \dPfScUniNc & \dPfScUniDac}
\newcommand{\dHsScHum}{+0.072 & +0.030 & \ensuremath{-}0.001}
\newcommand{\dHsScTch}{+0.106 & +0.006 & \ensuremath{-}0.004}
\newcommand{\dPfNavRegUni}{\ensuremath{-}3.9} \newcommand{\dPfNavRegUniSe}{0.4}
\newcommand{\dPfNavRegHum}{+1.2} \newcommand{\dPfNavRegHumSe}{0.8}
\newcommand{\dPfNavRegTch}{+0.7} \newcommand{\dPfNavRegTchSe}{0.7}
\newcommand{\dPfNavScUni}{\ensuremath{-}2.9}  \newcommand{\dPfNavScUniSe}{1.0}
\newcommand{\dPfNavScHum}{\ensuremath{-}0.2}  \newcommand{\dPfNavScHumSe}{0.7}
\newcommand{\dPfNavScTch}{\ensuremath{-}12.2} \newcommand{\dPfNavScTchSe}{1.7}
\newcommand{\nPfRegUniHug}{0.240} \newcommand{\nPfRegUniNav}{27.9}
\newcommand{\nPfRegHumHug}{0.213} \newcommand{\nPfRegHumNav}{27.4}
\newcommand{\nPfRegTchHug}{0.246} \newcommand{\nPfRegTchNav}{15.3}
\newcommand{\nPfScUniHug}{\nMUniHug} \newcommand{\nPfScUniNav}{\nMUniNav}
\newcommand{\nPfScHumHug}{\nMTokHug} \newcommand{\nPfScHumNav}{\nMTokNav}
\newcommand{\nPfScTchHug}{0.322} \newcommand{\nPfScTchNav}{44.9}
\newcommand{\nSubBc}{0.983 & 0.941 & 0.976 & 0.808 & 0.689}          %
\newcommand{\nSubUni}{0.978 & 0.936 & 0.977 & 0.756 & 0.581}         %
\newcommand{\nSubUniT}{0.979 & 0.923 & 0.974 & 0.757 & 0.424}        %
\newcommand{\nSubTokHum}{0.976 & 0.947 & 0.967 & 0.773 & 0.591}      %
\newcommand{\nSubTokTch}{0.969 & 0.941 & 0.965 & 0.764 & 0.541}      %
\newcommand{\nSubOursHum}{0.979 & 0.945 & 0.979 & 0.755 & 0.545}     %
\newcommand{\nSubOursTch}{0.956 & 0.829 & 0.941 & 0.822 & 0.424}     %
\newcommand{\nSubTokTchNav}{44.9}
\newcommand{\nSubOneBc}{0.983 & 0.941 & 0.995 & 0.996 & 0.976 & 0.808 & 0.949 & 0.976 & 0.689 & 0.813}
\newcommand{\nSubTwoBc}{0.854 & 0.828 & 0.892 & 0.988 & 0.840 & 0.813 & 0.503 & 0.974 & 0.690 & 0.523}
\newcommand{\nSubOneUni}{0.978 & 0.936 & 0.996 & 0.998 & 0.977 & 0.756 & 0.941 & 0.976 & 0.581 & 0.779}
\newcommand{\nSubTwoUni}{0.881 & 0.882 & 0.939 & 0.985 & 0.856 & 0.774 & 0.575 & 0.974 & 0.583 & 0.574}
\newcommand{\nSubOneUniT}{0.979 & 0.923 & 0.998 & 0.998 & 0.974 & 0.757 & 0.930 & 0.973 & 0.424 & 0.750}
\newcommand{\nSubTwoUniT}{0.893 & 0.857 & 0.922 & 0.982 & 0.869 & 0.789 & 0.581 & 0.962 & 0.407 & 0.546}
\newcommand{\nSubOneTokHum}{0.976 & 0.947 & 0.993 & 0.996 & 0.967 & 0.773 & 0.937 & 0.976 & 0.591 & 0.784}
\newcommand{\nSubTwoTokHum}{0.882 & 0.860 & 0.930 & 0.980 & 0.858 & 0.805 & 0.556 & 0.977 & 0.640 & 0.565}
\newcommand{\nSubOneTokTch}{0.969 & 0.941 & 0.993 & 0.996 & 0.965 & 0.764 & 0.934 & 0.977 & 0.541 & 0.766}
\newcommand{\nSubTwoTokTch}{0.879 & 0.865 & 0.930 & 0.978 & 0.854 & 0.802 & 0.578 & 0.979 & 0.564 & 0.570}
\newcommand{\nSubOneOursHum}{0.979 & 0.945 & 0.996 & 0.996 & 0.979 & 0.755 & 0.922 & 0.976 & 0.545 & 0.780}
\newcommand{\nSubTwoOursHum}{0.887 & 0.862 & 0.943 & 0.982 & 0.863 & 0.776 & 0.566 & 0.981 & 0.586 & 0.569}
\newcommand{\nSubOneOursTch}{0.956 & 0.829 & 0.988 & 0.984 & 0.941 & 0.822 & 0.910 & 0.959 & 0.424 & 0.656}
\newcommand{\nSubTwoOursTch}{0.869 & 0.797 & 0.910 & 0.979 & 0.831 & 0.836 & 0.580 & 0.961 & 0.307 & 0.483}
\newcommand{\nSubOneBcLk}{0.949}  \newcommand{\nSubOneOursLk}{0.922}
\newcommand{\nSubTwoBcNc}{0.854}   \newcommand{\nSubTwoOursNc}{0.887}
\newcommand{\nSubTwoBcDac}{0.828}  \newcommand{\nSubTwoOursDac}{0.862}
\newcommand{\nSubTwoBcEp}{0.813}   \newcommand{\nSubTwoOursEp}{0.776}
\newcommand{\nSubTwoBcFc}{0.690}   \newcommand{\nSubTwoOursFc}{0.586}
\newcommand{\nSubTwoBcLk}{0.503}   \newcommand{\nSubTwoOursLk}{0.566}
\newcommand{\nSubTwoBcDdc}{0.892}  \newcommand{\nSubTwoOursDdc}{0.943}
\newcommand{\nSubBcFc}{0.689} \newcommand{\nSubTokHumFc}{0.591} \newcommand{\nSubOursHumFc}{0.545}
\newcommand{\nSubUniFc}{0.581} \newcommand{\nSubUniTFc}{0.424} %
\newcommand{\nPaceHumNav}{44.8}  %
\newcommand{\nPaceTchNav}{32.7}  %
\newcommand{\dPaceNavArmZero}{\ensuremath{-}0.1}  %
\newcommand{\dPaceHug}{\ensuremath{-}0.010}     %
\newcommand{\nHybTpHpNav}{42.0}  %
\newcommand{\nHybHpTpNav}{33.2}  %
\newcommand{\nPaceShareNav}{77}  %
\newcommand{\nPaceShareNavRev}{96} %
\newcommand{\dHybPathNav}{\ensuremath{-}2.8}   %
\newcommand{\nSubHybTpHp}{0.986 & 0.903 & 0.981 & 0.743 & 0.530}  %
\newcommand{\nSubHybHpTp}{0.948 & 0.867 & 0.930 & 0.815 & 0.378}  %
\newcommand{\dPropPaceArmZero}{4.6}     %
\newcommand{\dSelPaceArmZero}{+0.2}  \newcommand{\dSelPaceOurs}{+3.4}  %
\newcommand{\nGsHh}{45.0 & 17.6 & 44.8 & 17.3}
\newcommand{\nGsHt}{44.2 & 17.0 & 43.9 & 17.3}
\newcommand{\nGsTh}{43.3 & 18.5 & 35.2 & 20.4}
\newcommand{\nGsTt}{44.9 & 17.8 & 32.7 & 20.7}
\newcommand{\nGsPropL}{-- & 18.4 / 23.0 & -- & 18.0 / 22.7}   %
\newcommand{\nGsRankTt}{0.26 & 0.39}       %
\newcommand{\nGsNSlow}{18.6 & 18.7}        %
\newcommand{\nGsPickSlow}{0.71 & 0.36}     %
\newcommand{\nGsSpScore}{\ensuremath{-}0.40 & \ensuremath{-}0.15}    %
\newcommand{\nGsSpOracle}{\ensuremath{-}0.06 & \ensuremath{-}0.12}   %
\newcommand{\nGsSpNoc}{\ensuremath{-}0.62 & \ensuremath{-}0.14}      %
\newcommand{\nGsSpDac}{\ensuremath{-}0.38 & \ensuremath{-}0.14}
\newcommand{\nGsSpTtc}{\ensuremath{-}0.65 & \ensuremath{-}0.35}
\newcommand{\nGsSpEp}{+0.17 & +0.49}
\newcommand{\nGsSpComfort}{\ensuremath{-}0.44 & \ensuremath{-}0.47}
\newcommand{\nGsSpScoreHum}{\ensuremath{-}0.17 & \ensuremath{-}0.14} %
\newcommand{\nGsOrTt}{0.58 & 0.54}         %
\newcommand{\nGsOrSlow}{0.70 & 0.73}       %
\newcommand{\nGsProbeEnc}{1.00}    %
\newcommand{\nGsUni}{0.69}         \newcommand{\nGsUniT}{0.80}      %
\newcommand{\nGsTok}{0.67}         \newcommand{\nGsTokT}{0.67}
\newcommand{\nGsDiffStateMin}{7.0} \newcommand{\nGsDiffStateMax}{7.4} %
\newcommand{\nGsUniRho}{0.83}      \newcommand{\nGsUniTRho}{0.81}   \newcommand{\nGsTokRho}{0.82} \newcommand{\nGsTokTRho}{0.82} %
\newcommand{\nGsUniHumPhoto}{1.09} \newcommand{\nGsUniHumRender}{1.17} %
\newcommand{\nGsUniTHumPhoto}{1.34} \newcommand{\nGsUniTHumRender}{1.22}
\newcommand{\nGsTokHumPhoto}{1.10} \newcommand{\nGsTokHumRender}{1.12}
\newcommand{\nGsTokTHumPhoto}{1.12} \newcommand{\nGsTokTHumRender}{1.05}
\newcommand{\nGsAdUni}{3.38}       \newcommand{\nGsAdUniT}{2.45}    \newcommand{\nGsAdUniRho}{0.22} \newcommand{\nGsAdUniTRho}{0.56}
\newcommand{\nGsAdUniHumPhoto}{0.94} \newcommand{\nGsAdUniTHumPhoto}{1.41} \newcommand{\nGsAdUniHumRender}{3.86} \newcommand{\nGsAdUniTHumRender}{3.70}
\newcommand{\nGsAdUniTchPhoto}{2.83} \newcommand{\nGsAdUniTTchPhoto}{2.78} \newcommand{\nGsAdUniTchRender}{2.43} \newcommand{\nGsAdUniTTchRender}{2.75}
 \newcommand{\nGsUniProbeSel}{0.52} %
\newcommand{\nGsSwap}{0.43}        \newcommand{\nGsSwapT}{1.07}     %
\newcommand{\nGapExN}{16}
\newcommand{\nGapExArcSwap}{0.1}   \newcommand{\nGapExArcSwapPos}{52}  %
\newcommand{\nGapExArcSwapT}{2.7}  \newcommand{\nGapExArcSwapTPos}{77} %
\newcommand{\nTeacherTowns}{8}       %
\newcommand{\nTeacherTiles}{12}      %
\newcommand{\nMaxAgents}{150}        %
\newcommand{\nTeacherSteps}{$\approx 10^{12}$} %
\newcommand{\nDaggerTiles}{22}       %
\newcommand{\nPairs}{85k}            %
\newcommand{\nStageOneLowSteps}{50M}   %
\newcommand{\nStageOneHighSteps}{25M}  %
\newcommand{\nImgResLow}{210$\times$126}
\newcommand{\nStageThreeSteps}{5M}   %
\newcommand{\nTokenDropout}{0.2}
\newcommand{\nImgRes}{434$\times$252}
\newcommand{\nTokGrid}{4$\times$16}
\newcommand{\nTokDim}{256}
\newcommand{\nQualWin}{14}       \newcommand{\nQualLoss}{5}

\newif\ifsuppinmain
\suppinmaintrue
\ifsuppinmain
  \renewcommand{\suppref}[1]{supp.\ \hyperref[#1]{Sec.~\ref*{#1}}}
  \renewcommand{\suppsecref}[1]{\hyperref[#1]{Sec.~\ref*{#1}}}
  \renewcommand{\mainref}[1]{\ref{#1}}
\else
  \usepackage{xr}
\fi

\definecolor{cvprblue}{rgb}{0.21,0.49,0.74}
\usepackage[pagebackref,breaklinks,colorlinks,allcolors=cvprblue]{hyperref}
\usepackage[capitalize,nameinlink]{cleveref}

\newcommand{\paperTitle}{PhotoDAgger: On-Policy Distillation of Self-Play Driving Policies into End-to-End Planners via Render-to-Photo Feature Translation}

\title{\paperTitle}

\author{Chihiro Noguchi \qquad Takaki Yamamoto \\
InfoTech,\ Toyota Motor Corporation\\
{\tt\small \{chihiro\_noguchi\_aa, takaki\_yamamoto\}@mail.toyota.co.jp}
}

\begin{document}
\maketitle
\begin{abstract}
Self-play reinforcement learning on vectorised state yields driving policies that are robust in
closed loop, but it needs far more simulator steps than can be rendered at scale, so end-to-end models that
drive from camera images cannot practically be trained this way. Distillation needs far fewer: the self-play
teacher can be distilled into an image-based student with DAgger on rendered states; the open problem is to make the resulting
skill survive the move from schematic renders to photographs. The closest prior work keeps the planner trained on
renders frozen and aligns the image encoder to it, so that at deployment the teacher's skill
reaches photographs only through a mapping fitted on logged pairs. We instead move the mapping out
of the deployed model and into training: \method{} adapts the planner itself to the photo domain by
DAgger on photo-domain features.
A feature translator, fitted on logged states where a photograph and a render are paired,
maps the rendered features of the student's own states into the photo domain, so that the planner
learns the teacher's labels there alongside photographs of logged states.
A source token tells the planner whether a label comes from the teacher or from a human;
deployed with the human token, the policy gains the teacher's closed-loop skill while keeping the
human driving style. In a controlled comparison, \method{} improves over behaviour cloning and
alignment-based transfer on the HUGSIM closed-loop benchmark while matching them on NAVSIM navhard.
\end{abstract}

\definecolor{deploypurple}{RGB}{128,70,160}
\begin{figure}[t]
\centering
\includegraphics[width=0.9868\linewidth]{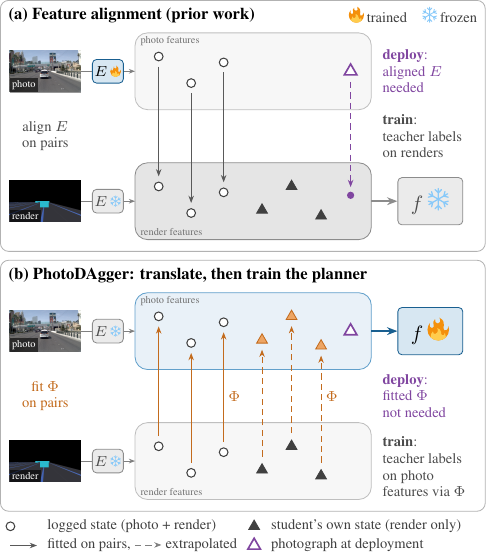}
\caption{Where the student learns the teacher's skill. Both methods fit a map between the domains on logged pairs
and extrapolate it beyond them (dashed). (a) Feature alignment \cite{rowe2026scaling} adapts the encoder $E$ to a
planner $f$ frozen on render features; at deployment, photographs still reach $f$ only through $E$, aligned on pairs
and extrapolated beyond them. (b) Our translator $\Phi$ carries the student's own states, which exist only as renders,
into the photo domain during training, so that $f$ learns the teacher's labels on photo features; at deployment, $f$
reads $E$'s photo features and no longer depends on the fitted $\Phi$.}
\label{fig:\currfilebase}%
\end{figure}
\section{Introduction}
\label{sec:intro}

Self-play reinforcement learning on vectorised state runs in simulators that step orders of magnitude faster
than any renderer---batched simulators reach hundreds of thousands of steps per second
\cite{cusumano2025robust,pufferdrive}---so a single training run can consume the billions of environment steps
that online reinforcement learning needs \cite{rowe2026scaling}. The policies it produces are robust in closed
loop: they recover from off-lane states and avoid collisions in situations that human driving logs rarely
contain. For end-to-end driving models, which must act from camera images, training this way is computationally
prohibitive: every environment step requires rendering, which limits image-based reinforcement learning to
orders of magnitude fewer steps.
The natural route to an image-based policy with this robustness is distillation: train the policy on privileged
state, then transfer it to an image-based student. Recent work does this inside the simulator
\cite{rowe2026scaling}: the states that the self-play policy visits are rendered,
and an image-based student is trained on those renders with DAgger \cite{ross2011reduction}, querying the
privileged teacher for labels in the states the student itself drives into. The resulting student inherits
the teacher's closed-loop skill on rendered images. But a
rendered image is not a photograph. To drive a real car, the student must act on real camera images, which it
has never seen during this training; and the states in which it acquired the teacher's skill---the states it drove into
itself---exist only as renders, because no human log contains them. How to make the teacher's closed-loop skill
survive this change of input is the question of this paper.

The work closest to ours \cite{rowe2026scaling} handles this change of input by \emph{feature alignment}: the
simulator-trained student's planner is kept frozen, and pairs of a real log frame and a render of the same
state are used to adapt the student's image encoder so that its features on the photograph match those that
the frozen student produces on the render. The planner itself never sees the photo domain. At deployment, the
teacher's skill reaches every real frame only through the adapted encoder, whose mapping is fitted on logged
pairs and must carry over to the states the student drives into; where it falls short there, the frozen
planner has no means to compensate. RAP \cite{feng2025rap} uses a related loss to augment human logs with
rasterised re-renders; its planner is trained on photographs, but the student's own states never enter its
training. Reconstructing the logged scenes lets the student drive in photo-realistic views
\cite{dacol2026opted,tian2025simscale}, but ties training to the reconstructed scenes, their fidelity off
the logged trajectory, and the cost of rendering them.

We keep the simulator's own renders as the training medium for the student's own states: they are cheap to produce
at the scale DAgger requires and are not limited to scenes for which a reconstruction exists; what they lack
is the appearance of a photograph. Rather than adapting the encoder to a frozen planner,
we therefore adapt the planner to the photo domain (\cref{fig:teaser}). In our method, \method{}, the planner is trained on photographs of logged states and
also learns the teacher's labels on the student's own states on photo-domain features. These features come from the first of our two
components, a \emph{feature translator} $\Phi$: fitted on log states for which both a photograph and
a render exist, it maps the image features of a render to where the
features of a photograph of the same state would lie. During training, $\Phi$ is applied only to the renders
of the student's own DAgger rollouts; at deployment the
student reads real images directly and $\Phi$ is discarded. For $\Phi$ to be learnable, the two feature spaces it
connects should be as close as possible, so we train one image encoder on simulator rollouts and human logs
together (\emph{co-training}); $\Phi$ then becomes a correction within a single feature space rather than a map between two
separately trained ones.

Co-training with the translator has a side effect that our second component addresses. Once teacher labels
arrive on photo-domain features, the planner receives teacher and human labels on the same kind of input, and
the two can disagree, since the self-play teacher neither drives like a person nor sees what the camera sees. A
\emph{source token} tells the planner which source a label comes from, so that the teacher's recovery
behaviour and the human's driving style can coexist in one network; the policy is deployed with the human
token.

On HUGSIM \cite{zhou2025hugsim}, which evaluates closed-loop driving in reconstructed real scenes outside the
training distribution, our method improves over behaviour cloning (BC) and over feature-alignment transfer
\cite{rowe2026scaling,feng2025rap}; on NAVSIM navhard \cite{cao2025pseudo}, which scores plans on real frames
from the training distribution and on synthetic views of nearby states, it performs on par with both.
The two proposed components are needed together: without the source token, the translator lowers navhard.

\noindent Our contributions are:
\begin{itemize}
  \item A feature translator, fitted on logged states where a photograph and a render are paired, that lets
        a DAgger student learn the teacher's labels on its own states on photo-domain features
        (\cref{sec:method:translator,sec:exp:ablation}).
  \item A source token that lets teacher and human labels coexist in one planner; deployed with the human
        token, the policy gains the teacher's closed-loop skill without taking on its driving style
        (\cref{sec:method:token,sec:ana:form}).
  \item A controlled comparison against BC and alignment-based transfer, and an analysis showing that the
        planner's output stops depending on the image domain once both label sources occur in both domains,
        and that without the token the translator brings the teacher's driving into the deployed output
        (\cref{sec:experiments,sec:analysis}).
\end{itemize}

\section{Related Work}
\label{sec:related}

\paragraph{End-to-end driving from cameras.}
Camera-based planners \cite{chitta2023transfuser,hu2023planning,jiang2023vad,jiang2024vadv2,weng2024paradrive,%
li2024hydramdp,li2025gtrs,liao2025diffusiondrive,guo2025ipad,kirby2026registers} are predominantly trained by
behaviour cloning on driving logs \cite{caesar2020nuscenes,caesar2021nuplan,dauner2024navsim}, which rarely
contain recoveries from the policy's own mistakes \cite{codevilla2019exploring}; open-loop metrics can hide the
resulting closed-loop brittleness \cite{dauner2023parting,zhai2023rethinking,li2024egostatus}. Remedies
synthesise off-log supervision from perturbed trajectories \cite{bansal2018chauffeurnet}, rasterised re-renders
\cite{feng2025rap}, novel-view synthesis along off-log trajectories \cite{yang2025driving}, or neural rendering with
pseudo-expert labels \cite{tian2025simscale,noguchi2026pseudo}.

\paragraph{Self-play and privileged teachers.}
Fast and increasingly batched driving simulators \cite{vinitsky2022nocturne,gulino2023waymax,li2023metadrive,%
kazemkhani2025gpudrive,pufferdrive} make self-play on privileged state feasible at scale; this alone yields robust
closed-loop driving \cite{cusumano2025robust,cornelisse2025building}, and small amounts of human data can make such policies
human-compatible \cite{cornelisse2024human,cornelisse2026human}. RL has also been run in
slower simulators and reconstructed scenes \cite{li2024think2drive,jaeger2025carl,gao2025rad,gao2026rad2,%
ni2025recondreamerrl,noguchi2026pseudo}. Privileged policies are usually transferred to sensors by distillation with on-policy
expert queries \cite{ross2011reduction}, in driving \cite{chen2020learning,zhang2021end} as in legged and
dexterous control \cite{lee2020learning,kumar2021rma,qi2022inhand}; alternatives reuse the frozen privileged
planner \cite{jia2023driveadapter} or reduce the learner--expert asymmetry \cite{nguyen2026lead}. Recent works distil self-play or RL teachers into camera
planners by DAgger on simulator renders \cite{rowe2026scaling}, through the teacher's rolled-out trajectories
\cite{he2026drivezero}, by aligning a vision backbone to the teacher's latent space \cite{xiong2026terratransfer},
or by on-policy supervision inside 3DGS reconstructions of real logs \cite{dacol2026opted}; Pictura
\cite{yin2026pictura} instead runs self-play on rendered egocentric views. We keep the distillation route and
address the change of the student's input from renders to photographs, without per-scene reconstruction.

\paragraph{Sim-to-real transfer and heterogeneous supervision.}
The sim-to-real gap is reduced by domain randomisation \cite{tobin2017domain}, image translation
\cite{zhu2017unpaired,hoffman2018cycada,bewley2018learning,rao2020rlcyclegan}, feature alignment with adversarial
\cite{ganin2016domain}, moment-matching \cite{long2015learning,sun2016deep} or optimal-transport
\cite{cheng2025generalizable} objectives, or cycle-consistent cross-domain correspondences for control
\cite{zhang2020learning,zhu2024cross,yao2026world}. In manipulation, sim-and-real co-training is a strong
baseline \cite{bousmalis2017using,maddukuri2025simandreal,wei2025empirical}, and its mechanisms---cross-domain
alignment versus distinctiveness---have been analysed \cite{lei2026mechanistic}. In driving, Gigapixel
\cite{rowe2026scaling} and RAP \cite{feng2025rap} align real-image features to those of rendered or raster
inputs (\cref{sec:intro}). Our translator uses the same paired data in the opposite direction, from renders to
photographs, applies it to rollout states that have no real counterpart, and uses it only during training.
Generalist robot policies are trained on many data sources \cite{octo2024,black2024pi0,wang2024scaling}; other
work conditions on supervision quality such as return or advantage \cite{kumar2019reward,physicalintelligence2025pi06}
or estimates demonstrator expertise \cite{beliaev2022imitation,kuhar2023learning}, and in sim-and-real co-training
a visible domain gap can help because the policy can tell the domains apart \cite{wei2025empirical}. SimScale
\cite{tian2025simscale} co-trains on human and pseudo-expert labels without telling the planner a label's source.
Our source token conditions on label provenance---teacher or human---rather than on input domain; teacher labels
also appear on photographs and human labels on renders, so the two are not confounded.

\section{Method}
\label{sec:method}

\subsection{Setup}
\label{sec:method:setup}
We distil a privileged self-play teacher $\pi_T$ into an image-based student $\pi_S$. The teacher is trained
by self-play on vectorised state in a batched simulator \cite{kazemkhani2025gpudrive,cusumano2025robust}
for a very large number of simulator steps (\cref{sec:exp:setup}), a scale that is affordable because it never
sees pixels. It is kept frozen while the student is trained. The student is a camera-only planner that splits into an \emph{image encoder} $E(\cdot)$, which maps the
camera images to a small set of image tokens, and a \emph{planner} $f(\cdot)$, which predicts a trajectory from
these tokens and an ego query carrying the ego status. Our method only uses this split; the concrete architecture
follows \cite{kirby2026registers} and is given in \cref{sec:exp:setup}. The simulator renders the student's cameras from the
same state the teacher acts on, so the student can be driven in closed loop inside the simulator.

\begin{figure}[t]
\centering
\includegraphics[width=0.9794\linewidth]{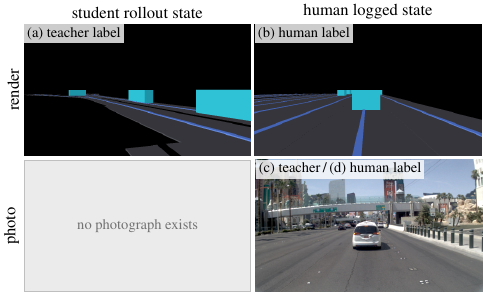}
\caption{The four training cells. Rows: image domain; columns: who drove into the state (the student or a human driver); tags: label source.
A logged state has both a simulator render~\cell{b} and a photograph, which serves both~\cell{c}
and~\cell{d}. A state the student drives into has only a render~\cell{a}; it is the only cell with
states visited by the student.}
\label{fig:samples}
\end{figure}

Training data fall into the four cells of \cref{fig:samples}. Cell~\cell{d} is standard behaviour cloning on
human logs. Cell~\cell{a} is DAgger: renders of states the student drives into, labelled by the teacher; it is
the only cell with states the student itself visits. Cells~\cell{b} and~\cell{c} remove the confound between image domain and
label source: logged states are re-rendered in the simulator with their human labels~\cell{b}, and the teacher
is run from the logged states to label the real photographs~\cell{c}.

\subsection{Training}
\label{sec:method:training}
\begin{figure*}[t]
\centering
\includegraphics[width=0.9964\linewidth]{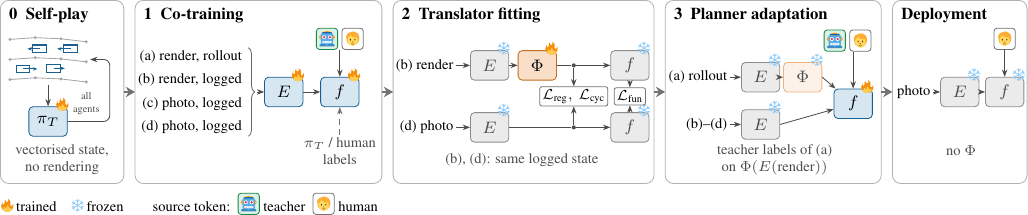}
\caption{Overview of the three training stages. $\pi_T$: self-play teacher, $E$: image encoder, $f$: planner,
$\Phi$: feature translator, \cell{a}--\cell{d}: training cells of \cref{fig:samples}. The source token
(\cref{sec:method:token}) tells the planner whether a label comes from the teacher or a human. Stage~0 trains $\pi_T$ by self-play on simulator state without pixels, following the recipe of Gigaflow~\cite{cusumano2025robust}; $\pi_T$
is then frozen and supplies the teacher labels of stages~1 and~3. Stage~1 co-trains $E$ and $f$ on all cells.
Stage~2 freezes $E$ and $f$ and fits $\Phi$, jointly with an inverse $\Phi^{-1}$, on render/photo pairs of the same
logged states: $\mathcal{L}_\text{reg}$ and $\mathcal{L}_\text{cyc}$ compare features, $\mathcal{L}_\text{fun}$
the frozen planner's outputs under every token. Stage~3 trains $f$ with the teacher's labels on translated features of cell~\cell{a}; the other
cells pass through $E$ unchanged. At deployment the student reads photographs with the human token and $\Phi$ is
discarded.}
\label{fig:overview}
\end{figure*}

As \cref{fig:overview} shows, the teacher is trained first (stage~0) and the student then in three stages: co-training
(\cref{sec:method:cotrain}), fitting the translator (\cref{sec:method:translator}) and adapting the planner
(\cref{sec:method:adapt}).

\definecolor{tokgreen}{RGB}{30,170,90}

\subsubsection{Co-training}
\label{sec:method:cotrain}
The image encoder and planner are trained on cells~\cell{a}--\cell{d}, with DAgger samples of~\cell{a}
interleaved with the offline cells~\cell{b}--\cell{d} at a fixed ratio of gradient steps. A single encoder
serves both domains and is trained with the planning loss only, with no term that aligns render and photo
features; the gap between the two domains is left to the translator of \cref{sec:method:translator}, which
acts on top of the encoder, frozen from here on.

\subsubsection{Fitting the translator}
\label{sec:method:translator}
The translator $\Phi$ acts on the encoder's output, a small set of image tokens, and maps features of a render
to where the features of a photograph of the same state would lie. It is a small network with attention
across the tokens (\suppsecref{sec:supp:translator}).

For every logged state in the human data we have both the photograph $x_r$ and the simulator render $x_s$
(cells~\cell{b} and~\cell{d} of \cref{fig:samples}). Writing $E_s=E(x_s)$ and $E_r=E(x_r)$, $\Phi$ and an inverse
map $\Phi^{-1}$ are trained jointly on these pairs with
\begin{align}
  \mathcal{L}_\text{reg} &= \|\Phi(E_s)-E_r\|^2+\|\Phi^{-1}(E_r)-E_s\|^2, \\
  \mathcal{L}_\text{cyc} &= \|\Phi^{-1}(\Phi(E_s))-E_s\|^2 \nonumber \\
  &\quad +\|\Phi(\Phi^{-1}(E_r))-E_r\|^2, \\
  \mathcal{L}_\text{fun} &= \textstyle\sum_\tau d\big(f(\Phi(E_s),\tau),\,f(E_r,\tau)\big),
\end{align}
where the \emph{functional} loss $\mathcal{L}_\text{fun}$ runs through the frozen planner and sums over the
source tokens $\tau$ of \cref{sec:method:token}, so that translated features not only lie close to photo
features but also lead the planner to the same output. $d$ compares the planner's outputs: the $\ell_1$ distance
between trajectories for a planner that regresses one trajectory, and, for one that scores a set of proposals,
the $\ell_1$ distances between corresponding proposals and between their scores. $\mathcal{L}_\text{cyc}$
acts as a regulariser that keeps $\Phi$ close to invertible. $\Phi$ is trained on
$\mathcal{L}_\text{reg}+\lambda_\text{cyc}\mathcal{L}_\text{cyc}+\lambda_\text{fun}\mathcal{L}_\text{fun}$.

\subsubsection{Adapting the planner}
\label{sec:method:adapt}
With the encoder still frozen, the planner is trained further on all cells, now with $\Phi$ applied to the
rendered features of cell~\cell{a}: the student drives its rollouts on $\Phi(E(x_s))$ with the human token, and the planner
receives $\Phi(E(x_s))$ with the teacher's label. $\Phi$
itself is kept fixed; training it together with the planner removes its benefit (\cref{sec:exp:ablation}).
Cells~\cell{b}--\cell{d} use $E(\cdot)$ directly. At deployment $\Phi$ is discarded and the student reads real
images through $E(\cdot)$.

\subsection{Source token}
\label{sec:method:token}
Through $\Phi$, the teacher's labels carry its recovery and collision avoidance into the photo domain, but also
its driving style. This style follows from a reward that is hard to shape towards human driving
\cite{cusumano2025robust,cornelisse2024human} and from privileged state, including agents occluded from the
cameras. The image domain is the only cue that separates the two label sources, and $\Phi$ is meant to remove it;
on photographs, the planner may then take on the teacher's style along with its closed-loop skill. We want the
teacher's skill, but the human's style.

We therefore give the planner the source explicitly: a learned embedding $e_\tau\in\mathbb{R}^{d}$, the
\emph{source token}, $\tau\in\{\text{teacher},\text{human}\}$, is added to the ego query of the
planner. Every training sample carries the token of its label source. The token enters
the planner only, not the encoder. Because teacher labels occur on photographs~\cell{c} as well as on
renders~\cell{a}, it encodes the source of the label and not the domain of the image. Without a token,
cells~\cell{b} and~\cell{c} give conflicting labels for the same input.

A planner that regresses one trajectory imitates the teacher's labels with the teacher token and the human's
labels with the human token, so the teacher's recovery and collision avoidance stay with the teacher token. We therefore use the variant of the planner
that generates a set of proposals and selects among them with a learned scorer \cite{kirby2026registers}. The
proposals are trained on the labels and depend on the token; the scorer predicts how well each proposal would
drive, with targets computed from the scene---collisions, drivable area, progress and comfort---that do not
depend on the source, and is trained on all four cells. Deployed with the human token, the planner thus selects
among human-like proposals with a scorer that has also learned from the teacher's rollouts. The gain needs
both: the token keeps the proposals of the human token human-like, and the scorer can only choose among them
(\cref{sec:ana:form}).

\section{Experiments}
\label{sec:experiments}

\subsection{Setup}
\label{sec:exp:setup}
\paragraph{Simulator and teacher.}
The teacher is trained by self-play in GPUDrive \cite{kazemkhani2025gpudrive} with the recipe of Gigaflow
\cite{cusumano2025robust}, using PPO \cite{schulman2017proximal} for \nTeacherSteps{} agent steps. Its worlds are
built on \nTeacherTowns{} synthetic town maps \cite{dosovitskiy2017carla} and \nTeacherTiles{} map tiles cut from
the four cities of nuPlan \cite{caesar2021nuplan}, and are populated procedurally with up to \nMaxAgents{}
vehicles, all controlled by the shared policy. The policy observes privileged vectorised state, and its reward
weights are sampled per agent as in \cite{cusumano2025robust}. The student's DAgger rollouts run on the same towns
and on \nDaggerTiles{} tiles of the same cities. Details are in \suppref{sec:supp:teacher}.

\paragraph{Rendering and real data.}
The human data are the navtrain split of NAVSIM \cite{dauner2024navsim}: \nPairs{} logged frames from nuPlan, each
with four camera images and the future trajectory of the human driver. The simulator renders camera images with a
rasteriser that draws only what it simulates---drivable area, lanes, vehicles as boxes and the state of traffic
lights (\cref{fig:samples}). The same renderer produces cell~\cell{a}, the student's DAgger rollouts, and cell~\cell{b}: each logged frame is
rebuilt on the map of its log with the logged vehicles and signal states and rendered from the camera poses of the
real rig, so that it pairs with its photograph (\suppref{sec:supp:render-logged}).

\paragraph{Student.}
The student follows DrivoR \cite{kirby2026registers}. Four camera images of \nImgRes{}, the resolution used by Gigapixel \cite{rowe2026scaling}, are encoded by a frozen
DINOv2 ViT-S/14 backbone \cite{oquab2024dinov2} with trainable LoRA adapters \cite{hu2022lora} and learned scene tokens;
the image encoder outputs \nTokGrid{} tokens of dimension \nTokDim{}, on which the translator acts. We use its scoring
variant: from these tokens and an ego query carrying the ego status, a transformer generates 64 trajectory
proposals, a scorer predicts the sub-scores of the PDM score \cite{dauner2024navsim} for each proposal, and
the highest-scoring proposal is executed.

\paragraph{Benchmarks.}
Our primary benchmark is HUGSIM \cite{zhou2025hugsim}, in which the policy drives in closed loop inside
Gaussian-splatting reconstructions of real scenes from four datasets. The scenes are outside the training
distribution. We use the 345 scenarios on which \cite{kirby2026registers,rowe2026scaling} report and average the HD-Score over
them. As a guardrail on driving within the training distribution,
we use NAVSIM navhard \cite{cao2025pseudo}, which scores a plan on a real frame and, in a second stage, on
synthetic views of nearby states, with the extended PDM score (EPDMS). We report the official EPDMS and the score
of the second stage.
We also drive the students in closed loop in our simulator, on the same scenes and vehicles for every
method (\suppref{sec:supp:simloop}).

\paragraph{Baselines.}
All baselines use the student's image encoder, planner, input resolution and learning-rate schedule.
\emph{BC} trains the student on human logs alone (cell~\cell{d}). \emph{Sim-only} trains it by DAgger in the simulator alone (cell~\cell{a}).
\emph{Gigapixel-style} transfer follows \cite{rowe2026scaling}: the image encoder of the sim-only student is adapted
with LoRA so that its features and planner outputs on a photograph match those of the frozen sim-only student on the render of the
same logged state, while the planner is kept frozen. \emph{RAP-style} transfer follows \cite{feng2025rap}: re-renders
of logged states, of perturbed ego poses and from other vehicles' viewpoints are added to the human data, together with RAP's spatial and global alignment losses between the
features of a photograph and of its re-render. Our re-implementations differ from the original papers in several
respects, which we list in \suppref{sec:supp:baselines}; we compare with them only inside our controlled setting.

\paragraph{Implementation details.}
Stage~1 runs for \nStageOneLowSteps{} simulator steps at \nImgResLow{} and then \nStageOneHighSteps{} at
\nImgRes{}, and stage~3 for \nStageThreeSteps{}. Further hyper-parameters are given in \suppref{sec:supp:impl}.

\subsection{Main results}
\label{sec:exp:main}
\Cref{tab:main} compares our method with the baselines and with co-training variants that lack the translator, the
source token or both. All co-training variants run stage~3 from the same co-trained models for \nStageThreeSteps{} steps,
so they differ only in the translator and the token.

On \hugsim{}, our method improves the HD-Score over BC by \dMvsBc{}, over the Gigapixel-style transfer by
\dMvsGp{} and over the RAP-style transfer by \dMvsRap{}. Route completion rises with it (\nMOursRc{} against \nMBcRc{}, \nMGpRc{} and
\nMRapRc{}), so the gain is not a more cautious policy that completes less. Neither alignment baseline improves over BC (\suppref{sec:supp:baselines}). Co-training without the
translator or the token scores \nMUniHug{}, at the level of BC (\dMUnivsBc{}) and of co-training with the token
(\nMTokHug{}). Our method adds \dMvsUni{} on top of it. The translator improves HUGSIM with and without the token
(\dPfScHum{} and \dPfScUni{}; examples in \suppref{sec:supp:hugqual}); \cref{sec:ana:form} analyses why the token is still needed. Without human labels, co-training on
teacher labels with $\Phi$ also scores above the Gigapixel-style transfer, which uses none either.

On \navhard{}, our method stays at the level of BC (\nMOursNav{} against \nScBcNav{}\,$\pm$\,\nMBcNavSe{} EPDMS), as do
co-training without the translator and both alignment baselines. The translator without the token is the exception:
it also improves HUGSIM, but lowers EPDMS (\dPfNavScUni{}), losing comfort and drivable-area compliance
(\cref{sec:ana:form}), and its trajectories on photographs move away from the human ones (\cref{sec:ana:gap}). This is
the cost that the token was introduced to avoid (\cref{sec:method:token}). Among the sub-scores of our method
(\cref{tab:sub}), comfort falls most (\nSubOursHumFc{} against \nSubBcFc{}), and is already lower in co-training with
the token before $\Phi$ (\nSubTokHumFc{}). The teacher-token rows of \cref{tab:sub} are analysed in \cref{sec:ana:pace}; both stages and all nine terms are in
\suppref{sec:supp:scsub}.

\begin{table*}[t]
  \centering
  \small
  \setlength{\tabcolsep}{4pt}
  \begin{tabular}{lccccccc}
    \toprule
    & human & student & align. & \multicolumn{2}{c}{\hugsim{} 345} & \multicolumn{2}{c}{\navhard} \\
    \cmidrule(lr){5-6}\cmidrule(lr){7-8}
    Method & labels & rollouts & & HD $\uparrow$ & RC $\uparrow$ & \epdms{} $\uparrow$ & S2 $\uparrow$ \\
    \midrule
    BC             & \cmark & \xmark & --        & \nScBcHug{} {\scriptsize$\pm$\nMBcHugSe} & \nMBcRc{} {\scriptsize$\pm$\nMBcRcSe} & \nScBcNav{} {\scriptsize$\pm$\nMBcNavSe} & \nMBcNavSii{} {\scriptsize$\pm$\nMBcNavSiiSe} \\
    Sim-only student                 & \xmark & \cmark & --        & \nMSimHug  & \nMSimRc & \nMSimNav  & \nMSimNavSii \\
    Gigapixel-style                  & \xmark & \cmark & out.+feat. & \nScGpHug{} {\scriptsize$\pm$\nMGpHugSe} & \nMGpRc{} {\scriptsize$\pm$\nMGpRcSe} & \nScGpNav{} {\scriptsize$\pm$\nMGpNavSe}  & \nMGpNavSii{} {\scriptsize$\pm$\nMGpNavSiiSe} \\
    RAP-style                        & \cmark & \xmark & sp.+glob. & \nScRapHug{} {\scriptsize$\pm$\nMRapHugSe} & \nMRapRc{} {\scriptsize$\pm$\nMRapRcSe} & \textbf{\nScRapNav}{} {\scriptsize$\pm$\nMRapNavSe} & \nMRapNavSii{} {\scriptsize$\pm$\nMRapNavSiiSe} \\
    \midrule
    Co-training, teacher labels only     & \xmark & \cmark & --        & \nMTchHug{} {\scriptsize$\pm$\nMTchHugSe}   & \nMTchRc{} {\scriptsize$\pm$\nMTchRcSe}   & \nMTchNav{} {\scriptsize$\pm$\nMTchNavSe}   & \nMTchNavSii{} {\scriptsize$\pm$\nMTchNavSiiSe} \\
    Co-training, teacher labels only + $\Phi$ & \xmark & \cmark & $\Phi$    & \nMTchTHug{} {\scriptsize$\pm$\nMTchTHugSe} & \nMTchTRc{} {\scriptsize$\pm$\nMTchTRcSe} & \nMTchTNav{} {\scriptsize$\pm$\nMTchTNavSe} & \nMTchTNavSii{} {\scriptsize$\pm$\nMTchTNavSiiSe} \\
    \midrule
    Co-training, no token            & \cmark & \cmark & --        & \nMUniHug{} {\scriptsize$\pm$\nMUniHugSe}   & \nMUniRc{} {\scriptsize$\pm$\nMUniRcSe}   & \nMUniNav{} {\scriptsize$\pm$\nMUniNavSe}   & \textbf{\nMUniNavSii}{} {\scriptsize$\pm$\nMUniNavSiiSe} \\
    Co-training, no token + $\Phi$       & \cmark & \cmark & $\Phi$    & \nMUniTHug{} {\scriptsize$\pm$\nMUniTHugSe} & \textbf{\nMUniTRc}{} {\scriptsize$\pm$\nMUniTRcSe} & \nMUniTNav{} {\scriptsize$\pm$\nMUniTNavSe} & \nMUniTNavSii{} {\scriptsize$\pm$\nMUniTNavSiiSe} \\
    Co-training, source token        & \cmark & \cmark & --        & \nMTokHug{} {\scriptsize$\pm$\nMTokHugSe}   & \nMTokRc{} {\scriptsize$\pm$\nMTokRcSe}   & \nMTokNav{} {\scriptsize$\pm$\nMTokNavSe}   & \nMTokNavSii{} {\scriptsize$\pm$\nMTokNavSiiSe} \\
    \textbf{\method} (token + $\Phi$)     & \cmark & \cmark & $\Phi$    & \textbf{\nMOursHug}{} {\scriptsize$\pm$\nMOursHugSe} & \nMOursRc{} {\scriptsize$\pm$\nMOursRcSe} & \nMOursNav{} {\scriptsize$\pm$\nMOursNavSe} & \nMOursNavSii{} {\scriptsize$\pm$\nMOursNavSiiSe} \\
    \bottomrule
  \end{tabular}
  \caption{Main results. \hugsim: HD-Score and route completion (RC) over the 345 scenarios; \navhard: official
  EPDMS and stage-2 score. Human labels / student rollouts: whether the training data include human-labelled logged
  states and teacher-labelled states the student drove into (\cref{fig:samples}). Co-training with and without the token uses all four cells, and with teacher labels
  only cells~\cell{a} and~\cell{c};
  each co-trained model comes from one stage-1 run, and seeds vary only stages~2 and~3. Rows with $\pm$: mean $\pm$ standard error over three seeds. Our method is
  evaluated with the human token.}
  \label{tab:main}
\end{table*}

\begin{table}[t]
  \centering
  \small
  \setlength{\tabcolsep}{2pt}
  \begin{tabular}{@{}llcccccc@{}}
    \toprule
    Method & Token & NC & DAC & TTC & EP & 2FC & \epdms{} \\
    \midrule
    BC                    & --      & \nSubBc      & \nScBcNav \\
    Co-train.             & none    & \nSubUni     & \nMUniNav \\
    Co-train. + $\Phi$       & none    & \nSubUniT    & \nMUniTNav \\
    Co-train.             & human   & \nSubTokHum  & \nMTokNav \\
                          & teacher & \nSubTokTch  & \nSubTokTchNav \\
    \textbf{\method}      & human   & \nSubOursHum & \nMOursNav \\
                          & teacher & \nSubOursTch & \nPaceTchNav \\
    \bottomrule
  \end{tabular}
  \caption{navhard sub-scores of the first stage (no at-fault collision, drivable-area compliance, time to
  collision, ego progress, two-frame extended comfort) and the official EPDMS, scoring planner after
  \nStageThreeSteps{} steps. The token rows evaluate the same weights with each token. Means over three seeds.}
  \label{tab:sub}
\end{table}

\subsection{Ablations}
\label{sec:exp:ablation}
\Cref{tab:ablation} varies how $\Phi$ is obtained and where it is applied. Every arm runs stage~3 from the same co-trained
model with the source token for \nStageThreeSteps{} on-policy steps and is evaluated with the human token. Without
$\Phi$, stage~3 reaches \nMTokHug{} on \hugsim; our translator raises this to \nMOursHug{}.

A translator fitted with $\mathcal{L}_\text{reg}$ alone reaches \nAblRegHug{} (\dAblRegvsNoT{} over no $\Phi$), most
of the gain. $\mathcal{L}_\text{fun}$ adds \dAblOursvsNoFun{} on top of $\mathcal{L}_\text{reg}$
and $\mathcal{L}_\text{cyc}$ (\nAblNoFunHug{} to \nMOursHug{} on average, and higher in each of the three seeds), but only together with $\mathcal{L}_\text{cyc}$:
without it, $\mathcal{L}_\text{fun}$ does not improve on the regression alone (\nAblNoCycHug{}), and on its own it
gains nothing (\nAblFunHug{}). $\mathcal{L}_\text{cyc}$ is thus not a gain by itself (\dAblNoFunvsReg{} when added
to $\mathcal{L}_\text{reg}$ alone) but the condition under which $\mathcal{L}_\text{fun}$ helps.

Starting from our $\Phi$ and training it further with the planner on the DAgger loss (``ours, unfrozen'') removes the gain (\nAblJointHug{}), presumably
because nothing then ties $\Phi$ to the photo domain. Applying the fixed $\Phi$ to logged rather than visited states also fails: in ``ours, logged''
the DAgger samples enter untranslated, as without $\Phi$, and every DAgger update is followed by one update on
teacher-labelled renders of logged states (cell~\cell{c}) read through $\Phi$. Although the planner receives as
many updates through $\Phi$ as in ours, these revisit a fixed set of logged states rather than new states the
student drives into, and this falls below no $\Phi$ (\nAblTlogHug{}, \dAblTlogvsNoT{}), in route completion as well
(\nAblTlogRc{}). The gain thus comes from applying $\Phi$ where the student drives. No arm changes \navhard{}
(\nAblNavMin{}--\nAblNavMax{}), as all are evaluated with the human token (\cref{sec:ana:form}).

Fitted instead between a separately trained sim-only student and BC model, whose features lie much further apart,
$\Phi$ yields a policy well below co-training on \hugsim{} for both planners (\suppref{sec:supp:cross}).

\begin{table}[t]
  \centering
  \footnotesize
  \setlength{\tabcolsep}{1.0pt}
  \begin{tabular}{@{}lccccccc@{}}
    \toprule
    & & & & & \multicolumn{2}{c}{\hugsim{} 345} & \navhard \\
    \cmidrule(lr){6-7}\cmidrule(lr){8-8}
    $\Phi$ & $\mathcal{L}_\text{reg}$ & $\mathcal{L}_\text{cyc}$ & $\mathcal{L}_\text{fun}$ & fixed & HD $\uparrow$ & RC $\uparrow$ & \epdms{} $\uparrow$ \\
    \midrule
    none                          & --     & --     & --     & --     & \nMTokHug{} {\scriptsize$\pm$\nMTokHugSe}       & \nMTokRc{}       & \nMTokNav{} {\scriptsize$\pm$\nMTokNavSe} \\
    $\mathcal{L}_\text{fun}$ only & \xmark & \xmark & \cmark & \cmark & \nAblFunHug{} {\scriptsize$\pm$\nAblFunHugSe}     & \nAblFunRc{}     & \nAblFunNav{} {\scriptsize$\pm$\nAblFunNavSe} \\
    $\mathcal{L}_\text{reg}$ only & \cmark & \xmark & \xmark & \cmark & \nAblRegHug{} {\scriptsize$\pm$\nAblRegHugSe}     & \nAblRegRc{}     & \nAblRegNav{} {\scriptsize$\pm$\nAblRegNavSe} \\
    w/o $\mathcal{L}_\text{cyc}$  & \cmark & \xmark & \cmark & \cmark & \nAblNoCycHug{} {\scriptsize$\pm$\nAblNoCycHugSe} & \nAblNoCycRc{}   & \nAblNoCycNav{} {\scriptsize$\pm$\nAblNoCycNavSe} \\
    w/o $\mathcal{L}_\text{fun}$  & \cmark & \cmark & \xmark & \cmark & \nAblNoFunHug{} {\scriptsize$\pm$\nAblNoFunHugSe} & \nAblNoFunRc{}   & \nAblNoFunNav{} {\scriptsize$\pm$\nAblNoFunNavSe} \\
    \textbf{ours}                 & \cmark & \cmark & \cmark & \cmark & \textbf{\nMOursHug}{} {\scriptsize$\pm$\nMOursHugSe} & \textbf{\nMOursRc} & \nMOursNav{} {\scriptsize$\pm$\nMOursNavSe} \\
    \midrule
    ours, unfrozen                & \cmark & \cmark & \cmark & \xmark & \nAblJointHug{} {\scriptsize$\pm$\nAblJointHugSe} & \nAblJointRc{} & \nAblJointNav{} {\scriptsize$\pm$\nAblJointNavSe} \\
    ours, logged                  & \cmark & \cmark & \cmark & \cmark & \nAblTlogHug{} {\scriptsize$\pm$\nAblTlogHugSe} & \nAblTlogRc{} & \nAblTlogNav{} {\scriptsize$\pm$\nAblTlogNavSe} \\
    \bottomrule
  \end{tabular}
  \caption{Ablation of how the translator is obtained and where it is applied (\cref{sec:exp:ablation}).
  \hugsim: 345-scenario HD-Score and route completion; \navhard: official EPDMS.}
  \label{tab:ablation}
\end{table}

\section{Analysis}
\label{sec:analysis}

\subsection{Which token receives the gain of \texorpdfstring{$\Phi$}{Phi}}
\label{sec:ana:form}
\Cref{sec:method:token} chose a scoring planner so that the teacher's skill can reach the human
token. To test this choice, \cref{tab:form} gives the effect of $\Phi$ (with minus without, from the
same co-trained model) for both planners, without the token and with each token at evaluation.
Models with and without the token come from one stage-1 run each, and seeds vary only stages~2 and~3, so here and in
\cref{sec:ana:gap} we give the effect of $\Phi$ within each model.

With the token, $\Phi$ improves HUGSIM by the same amount for both planners when they drive with the teacher token
(\dPfRegTch{} and \dPfScTch{}); the translator carries the teacher's skill to photographs whatever the planner.
With the human token, with which the student is deployed, the regression planner keeps \dPfRegHum{}, whereas the scoring planner keeps all of it (\dPfScHum{}). This is what
\cref{sec:method:token} anticipates: the human mode of the regression planner is trained only on human targets, so
what $\Phi$ teaches stays with the teacher token, whereas the targets of the scorer do not depend on the source, and
what it learns on translated rollouts applies to the proposals of the human token as well. Without the token, $\Phi$ raises HUGSIM for both planners as well (\dPfRegUni{} and \dPfScUni{}) but
costs both on navhard (\dPfNavRegUni{} and \dPfNavScUni{} EPDMS); only the scoring planner with the
token gains on HUGSIM with the deployed token and keeps navhard (\dPfNavScHum{}).

With and without the token, $\Phi$ raises the route completion of the scoring planner alike
(\dPfScUniRc{} RC), but reduces collisions only with the token (\dPfScHumNc{} against \dPfScUniNc{}
NC; \suppref{sec:supp:hugsub}). Without it, the teacher's labels meet the human ones on photo-domain
features with nothing to tell them apart, and the deployed planner takes on the teacher's comfort:
two-frame comfort on navhard falls from \nSubUniFc{} to \nSubUniTFc{}, the value of our model with
the teacher token, whereas ours keeps \nSubOursHumFc{} with the human token (\cref{tab:sub}): the
token keeps the teacher's driving with the teacher token.

\begin{table}[t]
  \centering
  \small
  \setlength{\tabcolsep}{3pt}
  \begin{tabular}{@{}llcccc@{}}
    \toprule
    & & \multicolumn{2}{c}{\hugsim} & \multicolumn{2}{c}{\navhard} \\
    \cmidrule(lr){3-4}\cmidrule(lr){5-6}
    Planner & Token & w/o $\Phi$ & \shortstack{$\Delta$\\(w/ vs.\ w/o $\Phi$)} & w/o $\Phi$ & \shortstack{$\Delta$\\(w/ vs.\ w/o $\Phi$)} \\
    \midrule
    Reg.    & none    & \nPfRegUniHug & \dPfRegUni{} {\scriptsize$\pm$\dPfRegUniSe} & \nPfRegUniNav & \dPfNavRegUni{} {\scriptsize$\pm$\dPfNavRegUniSe} \\
            & human   & \nPfRegHumHug & \dPfRegHum{} {\scriptsize$\pm$\dPfRegHumSe} & \nPfRegHumNav & \dPfNavRegHum{} {\scriptsize$\pm$\dPfNavRegHumSe} \\
            & teacher & \nPfRegTchHug & \dPfRegTch{} {\scriptsize$\pm$\dPfRegTchSe} & \nPfRegTchNav & \dPfNavRegTch{} {\scriptsize$\pm$\dPfNavRegTchSe} \\
    \midrule
    Scoring & none    & \nPfScUniHug & \dPfScUni{} {\scriptsize$\pm$\dPfScUniSe} & \nPfScUniNav & \dPfNavScUni{} {\scriptsize$\pm$\dPfNavScUniSe} \\
            & human   & \nPfScHumHug & \dPfScHum{} {\scriptsize$\pm$\dPfScHumSe} & \nPfScHumNav & \dPfNavScHum{} {\scriptsize$\pm$\dPfNavScHumSe} \\
            & teacher & \nPfScTchHug & \dPfScTch{} {\scriptsize$\pm$\dPfScTchSe} & \nPfScTchNav & \dPfNavScTch{} {\scriptsize$\pm$\dPfNavScTchSe} \\
    \bottomrule
  \end{tabular}
  \caption{Effect of the translator for each planner and token (token used at evaluation). $\Delta$: stage~3
  with $\Phi$ minus without $\Phi$, from the same co-trained model, after \nStageThreeSteps{} steps.}
  \label{tab:form}
\end{table}

\paragraph{Why the teacher token scores lower on navhard.}
\label{sec:ana:pace}
For the scoring planner, we evaluate the same weights with the human and the teacher token, so that the image
features and the planner are identical and only the label source that the planner imitates changes. They score
\nPaceHumNav{} EPDMS on navhard with the human token and \nPaceTchNav{} with the teacher token, while on HUGSIM the
two tokens differ little (\dPaceHug{}). With the teacher token, the sub-scores show more progress but less comfort
and drivable-area compliance (\cref{tab:sub}); since EPDMS multiplies a weighted sum of progress, time to collision
and comfort by penalties such as drivable-area compliance, a faster pace can lose more than it gains. To separate the teacher's pace from its path, we drive the path of the teacher token at the pace of
the human token, re-sampling the former at the arc lengths that the latter reaches at each time step, and the
reverse. The teacher's path at the human pace scores \nHybTpHpNav{}, recovering \nPaceShareNav{}\% of the gap
between the two tokens, and the human path at the teacher's pace falls to \nHybHpTpNav{}, losing \nPaceShareNavRev{}\%
of it. Most of what navhard penalises in the teacher token is therefore its pace, not where it drives; the path
accounts for the remaining \dHybPathNav{} EPDMS, mostly through drivable-area compliance (\suppref{sec:supp:pace}).

Without $\Phi$, the two tokens are indistinguishable on navhard (\dPaceNavArmZero{}), although the proposals of the
teacher token are faster by \dPropPaceArmZero{}\,m over 4\,s, with and without $\Phi$ alike. Without $\Phi$ the scorer
selects human-paced ones among them (\dSelPaceArmZero{}\,m); with $\Phi$ it selects faster ones (\dSelPaceOurs{}\,m)
with either token, although the best of the slower ones scores higher under the PDM oracle
(\suppref{sec:supp:gensc}). The human token is unaffected, its proposals containing few such fast trajectories
(\cref{sec:method:token}). The regression planner, with no scorer, separates the two tokens already without $\Phi$
(\nPfRegHumNav{} against \nPfRegTchNav{}, \cref{tab:form}).

\begin{figure*}[t]
\centering
\includegraphics[width=\textwidth]{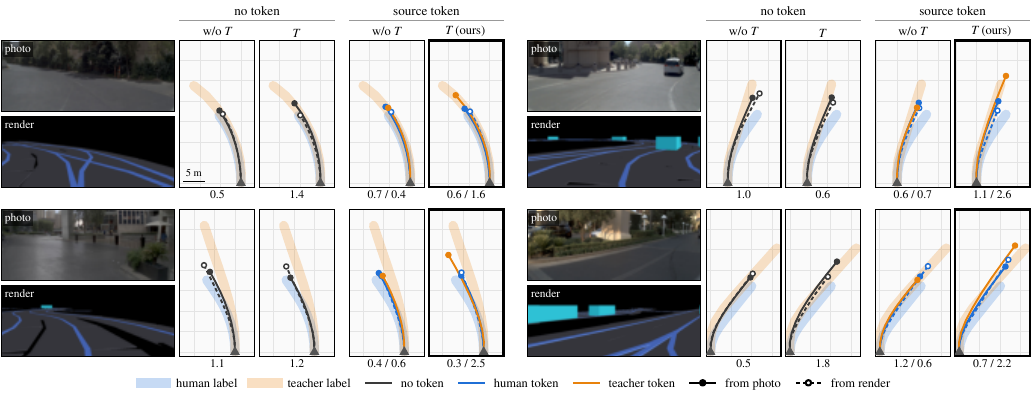}
\caption{Four logged validation states: photograph, render of the same state, and the trajectories that the four
planners of \cref{tab:gap} (seed~0) select, in bird's-eye view (forward up, one scale). Colour: label source (human
blue, teacher orange; grey without a token); line style: image (photograph solid, render dashed); dots: 4\,s; bands:
human and teacher labels. Below each panel: photograph-vs-render distance (human token) and, for the token planners,
human-vs-teacher-token distance on the photograph, in metres. With and without the token, both images lead to
nearly the same trajectory. With $\Phi$, the teacher token on the photograph makes it faster and closer to the teacher
label, without $\Phi$ it does not.
The states are chosen for visible differences; \suppref{sec:supp:gapex} shows \nGapExN{} drawn at random.}
\label{fig:gap}
\end{figure*}

\subsection{Where the domain gap closes}
\label{sec:ana:gap}
For logged states we have the photograph and its render, so we can ask where the model
stops distinguishing them (\cref{tab:gap,fig:gap}). A linear probe separates the two domains perfectly at the
encoder output of every model (\nGsProbeEnc{}): the planner is always told which domain it sees.

With all four cells, the planner does not switch, with or without the token. Without the token, it
selects trajectories \nGsUni{}\,m apart from the same state (two different states:
\nGsDiffStateMin{}--\nGsDiffStateMax{}\,m), its scorer ranks the proposals alike on the two domains
(Spearman \nGsUniRho{}), a probe on the selected trajectories is near chance (\nGsUniProbeSel{}),
and both domains lead to human-like trajectories, as with the token. What closes the gap at the
output is that both label sources occur in both domains (cells~\cell{b} and~\cell{c}): trained on
cells~\cell{a} and~\cell{d} only, the planner switches with the image domain
(\suppref{sec:supp:gap2cell}).

$\Phi$ is where the token matters. With the token, $\Phi$ leaves the gap and the trajectories on
photographs unchanged (\nGsTokT{}\,m and \nGsTokTHumPhoto{}\,m to the human) and strengthens the
token instead: swapping the human for the teacher token on the same photograph moves the selected
trajectory by \nGsSwapT{}\,m rather than \nGsSwap{}\,m. Without the token, $\Phi$ moves the
trajectories on photographs, with which the planner is deployed, away from the human one
(\nGsUniTHumPhoto{} against \nGsUniHumPhoto{}\,m), consistent with \cref{sec:ana:form}. With $\Phi$,
the label source rather than the image domain is the main axis of the output only with the token;
the teacher's pace stays with the teacher token (\cref{sec:ana:pace}).

Agreement on logged states is what co-training trains for. The student's own states have no photograph and reach
the planner only as renders, whose features the encoder keeps apart from those of photographs, so what it learns
on them need not carry to photographs; this is what $\Phi$ addresses (\cref{sec:intro}), and it helps only when
applied to these states, not to logged ones (\cref{sec:exp:ablation}).

\begin{table}[t]
  \centering
  \small
  \setlength{\tabcolsep}{3pt}
  \begin{tabular}{@{}lcccc@{}}
    \toprule
    & \multicolumn{2}{c}{no token} & \multicolumn{2}{c}{source token} \\
    \cmidrule(lr){2-3}\cmidrule(lr){4-5}
    & w/o $\Phi$ & w/ $\Phi$ & w/o $\Phi$ & w/ $\Phi$ \\
    \midrule
    Photo vs.\ render [m] $\downarrow$  & \nGsUni & \nGsUniT & \nGsTok & \nGsTokT \\
    Human vs.\ teacher token, photo [m] & -- & -- & \nGsSwap & \nGsSwapT \\
    Scorer rank corr.\ $\uparrow$       & \nGsUniRho & \nGsUniTRho & \nGsTokRho & \nGsTokTRho \\
    To human traj., photo [m]           & \nGsUniHumPhoto & \nGsUniTHumPhoto & \nGsTokHumPhoto & \nGsTokTHumPhoto \\
    To human traj., render [m]          & \nGsUniHumRender & \nGsUniTHumRender & \nGsTokHumRender & \nGsTokTHumRender \\
    \bottomrule
  \end{tabular}
  \caption{Photographs vs.\ renders of the same logged validation states (scoring planner, stage~3;
  human token where there is one). Distances: median ADE between selected trajectories, or to the
  logged human one (two different states: \nGsDiffStateMin{}--\nGsDiffStateMax{}\,m). Rank corr.:
  Spearman, of the scorer's ranking of the proposals on both images.}
  \label{tab:gap}
\end{table}

\section{Conclusion}
\label{sec:conclusion}

We distil a self-play teacher trained on vectorised state into a planner that drives from real camera images.
A feature translator, fitted on paired logged states, lets the planner learn the teacher's labels on the
student's own, render-only states on photo-domain features, and a source token keeps the teacher's and the
human labels apart.
In a controlled comparison, this raises the HUGSIM HD-Score above behaviour cloning and alignment-based transfer
while keeping navhard at their level, and the translator does so only together with the token.

\paragraph{Limitations.}
$\Phi$ is defined on a fixed image encoder, so the planner is trained further on a frozen encoder rather than
jointly with it, and $\Phi$ must be re-fitted whenever the encoder changes; training the encoder and $\Phi$ together
is left open. $\Phi$ is supervised only on logged states and reaches the student's states by extrapolation. Which of these
states carry the gain, recoveries from the student's own mistakes or on-policy states in general, we do not separate.
The comparison with and without the token rests on one stage-1 run per model. The teacher does not drive like a person: it transfers recovery and
collision avoidance, while pace has to come from the human labels, and the source token keeps the two apart.
A teacher with a human style might make the token unnecessary.

{
    \small
    \bibliographystyle{ieeenat_fullname}
    \bibliography{main}
}

\ifsuppinmain
  \clearpage
  \twocolumn[{\centering{\Large\bfseries \paperTitle\par}\vspace{0.5em}{\large\bfseries Supplementary Material\par}\vspace{1.5em}}]
  \appendix
  \setcounter{figure}{0}
  \setcounter{table}{0}
  \renewcommand{\thefigure}{S\arabic{figure}}
  \renewcommand{\thetable}{S\arabic{table}}
  \setcounter{dbltopnumber}{1}
\section{Implementation details}
\label{sec:supp:impl}
This section gives the settings of each training stage: the teacher (stage~0) in \cref{sec:supp:teacher},
DAgger and co-training (stage~1) in \cref{sec:supp:dagger}, the re-renders of logged states in \cref{sec:supp:render-logged}, the translator (stage~2) in
\cref{sec:supp:translator} and the adaptation of the planner (stage~3) in \cref{sec:supp:adapt}.

\paragraph{Student.} The student follows the scoring variant of DrivoR \cite{kirby2026registers}. The image
encoder is a DINOv2 ViT-S/14 with four registers whose weights stay frozen; only LoRA adapters of rank 32 are
trained. Each of the four cameras is read out into 16 scene tokens of width 256. The planner decodes 64
trajectory proposals of 8 poses over 4\,s from these tokens and the ego query, to which the source token is added.
A scorer predicts, for every proposal, the sub-scores no-collision, drivable area, time to collision, ego progress
and comfort, and the proposal with the highest combined score is executed; as in the PDM score, the no-collision
and drivable-area scores multiply a weighted sum of the other three (weights 5, 5 and 2). The proposals
are trained by winner-takes-all $\ell_1$ regression to the label trajectory, with samples whose navigation command
is a left or right turn weighted 5 in the loss and all others 1. The scorer is trained by binary cross-entropy against targets computed from the
scene rather than from the label: on the logged states of cells~\cell{b}--\cell{d}, the PDM sub-scores from the
navtrain metric cache; on the rollout states of cell~\cell{a}, the same sub-scores computed geometrically in the
simulator.

\paragraph{Initialisation.} Before DAgger, the student is trained for 8 epochs by behaviour cloning on teacher
trajectories recorded in the simulator (batch 8, learning rate $2\times10^{-4}$), with the same winner-takes-all
loss and randomly initialised proposal queries.

\subsection{Self-play teacher}
\label{sec:supp:teacher}
\paragraph{Maps and agents.} The teacher is trained first on 8 CARLA towns (Town01--07, Town10HD), each in 16
variants obtained, as in \cite{cusumano2025robust}, by a random affine transform of the map (scaling, shear and
reflection), and later on these towns mixed with 12 tiles cut from the four nuPlan cities (Boston, Las Vegas,
Pittsburgh, Singapore). In the mix, each tile is repeated four times, so that about a quarter of the 512 parallel
worlds are nuPlan tiles. Each world is populated procedurally
with between 1 and 150 vehicles, all controlled by the policy. The size of each vehicle is drawn at random, its
length from $U(0.8, 7)$\,m and its width from $U(0.8, 3)$\,m, with the width capped at the length. Following
\cite{cusumano2025robust}, 5\% of the agents
are blind (they do not observe other vehicles) and 10\% brake hard at random; both are excluded from the loss.
Vehicles follow a jerk-controlled kinematic bicycle model with 12 discrete actions at $\Delta t=0.3$\,s, with the
speed capped at 20\,m/s. Episodes last 1,200 steps (360\,s). An agent has reached its goal when it comes within a
radius drawn per agent from $U(6, 12)$\,m, and it is then re-routed. A collision or leaving the road does not stop
an agent: it is penalised and keeps driving, but vehicles cannot drive through each other, as any
overlap is resolved within the same step.

\paragraph{Traffic lights.} The lights follow random schedules rather than the timing plans of the maps. Each light
cycles on its own, with red and green durations drawn from $U(0.3, 10)$\,s, yellow from $U(1.5, 2.25)$\,s and a
random phase offset. At each reset, all lights of a world stay
green with probability 0.25 and one signal group stays green with probability 0.2; in addition, 20\% of the
lights are removed.

\paragraph{Observation.} The policy observes its own kinematic state; the 20 nearest vehicles within 200\,m,
selected by distance only, so that vehicles occluded from the cameras are included; the 80 nearest lane points and
the 64 nearest road-boundary points; points along its route; the state of the traffic lights together with the
time to their next change; and its own reward weights.

\paragraph{Reward.} \Cref{tab:supp:reward} lists the terms. The weights of 13
terms are drawn uniformly per agent from their ranges at every reset and given to the policy as input. Two terms
have fixed weights, and a time-to-collision penalty is applied outside the conditioning. Our red-light and reverse
penalties are larger than in \cite{cusumano2025robust},
and the time-to-collision and route-deviation terms are our additions.

\begin{table}[h]
  \centering
  \small
  \begin{tabular}{@{}ll@{}}
    \toprule
    Term & Weight \\
    \midrule
    \multicolumn{2}{@{}l}{\emph{Drawn per agent}} \\
    collision ($+$ $-0.1|v|$ at impact) & $[-3, 0]$ \\
    off-road                    & $[-3, 0]$ \\
    red light                   & $[-6, -4]$ \\
    reverse                     & $[-0.5, -0.05]$ \\
    route deviation             & $[-0.05, 0]$ \\
    comfort ($|a|>3$\,m/s$^2$)  & $[-0.333, 0]$ \\
    goal reached                & $[1, 2]$ \\
    velocity alignment          & $[0, 1]$ \\
    lane alignment              & $[2.5\text{e-}4, 2.5\text{e-}2]$ \\
    lane centre                 & $[2.5\text{e-}4, 7.5\text{e-}3]$ \\
    \quad lane-centre offset    & $[-0.5, 0.5]$ \\
    wrong way, overspeed, goal progress & $0$ \\
    \midrule
    \multicolumn{2}{@{}l}{\emph{Fixed}} \\
    velocity                    & $7.5\times10^{-4}$ \\
    timestep                    & $-7.5\times10^{-6}$ \\
    time to collision$^*$ & $-0.05$ \\
    \bottomrule
  \end{tabular}
  \caption{Reward terms of the teacher and their weights. Values are as configured; some terms are further scaled
  by $\Delta t$ per step. The lane-centre offset is the lateral offset the agent is rewarded for holding, not a
  weight. $^*$Not part of the conditioning.}
  \label{tab:supp:reward}
\end{table}

\paragraph{Training.} The first $5.8\times10^{11}$ agent steps are on the CARLA towns alone and the remaining steps
up to $10^{12}$ on the mix. The teacher uses PPO \cite{schulman2017proximal} with learning rate $5\times10^{-4}$ (cosine),
$\gamma=0.999$, $\lambda=0.95$, 3 epochs, clip 0.2, entropy coefficient 0.01, advantage filtering and rollouts of
128 steps, on 8 GPUs with 36.8M agent steps per update. The network encodes
each entity type with a shared MLP ($64\to128$) followed by max-pooling, then a 3-layer MLP of width 1024, with a
separate critic and no recurrence.

\subsection{Stage 1: DAgger and co-training}
\label{sec:supp:dagger}
Rollouts run on the \nTeacherTowns{} CARLA towns of \cref{sec:supp:teacher} and on \nDaggerTiles{} nuPlan
tiles that cover the same four cities, a finer tiling than the \nTeacherTiles{} tiles the teacher was
trained on, with 8 worlds per GPU on 8 GPUs; in each world, 6 agents carry cameras and are driven by the student, and the other
vehicles by the teacher. Every 20 simulator steps (2\,s), the simulator is forked at the current state and the
teacher drives all agents for 4\,s; the trajectory of each camera agent in this fork is its label. A label is
discarded if its fork contains a collision between vehicles or takes the vehicle more than 2\,m outside the
drivable area. Rollouts drive with the teacher token.

Labels enter a replay buffer of 25{,}000 samples per GPU. One gradient step on a minibatch of 8 replay samples
per GPU follows every simulator step, and every 10th step is instead taken on cells~\cell{b}--\cell{d} with
8 samples per GPU. With probability \nTokenDropout{}, a training sample is given no source token. We use AdamW with learning rate
$2\times10^{-4}$, decayed by $0.1$ after 40M steps, for the \nStageOneLowSteps{} steps at \nImgResLow{}, and
$2\times10^{-5}$ for the \nStageOneHighSteps{} steps at \nImgRes{}.

As in DAgger \cite{ross2011reduction}, each agent in a stage-1 rollout is driven by the teacher with probability
$\beta$ and by the student otherwise; the teacher labels every visited state either way. $\beta$ falls linearly
from 1 to 0 over the first 4M agent steps of each resolution phase and stays at 0 afterwards, so the student drives
alone for most of the training.

\subsection{Rendering of logged states}
\label{sec:supp:render-logged}
Each navtrain frame is rebuilt as a simulator scene that holds the logged world state at that frame, and
rendered once.

\paragraph{Map.} Roads are taken from the nuPlan map of the log and converted by the same code as the nuPlan
tiles of the teacher's and the student's worlds (\cref{sec:supp:teacher}): lane centrelines with their measured
widths, which form the drivable area. All lanes touching a 150\,m box around the ego
are kept. As in the tiles, crosswalks, stop signs and painted lines are not converted.

\paragraph{Vehicles.} The logged vehicles are placed as boxes at their logged poses with their logged lengths
and widths, nearest first, up to 31 per frame. On 24\% of the training frames more vehicles lie in the box, and
the more distant ones (8 in the median of these frames) are missing.

\paragraph{Traffic lights.} A signalised lane connector receives the state the frame records (red or green),
held fixed. Connectors whose state the frame does not record are left without a light rather than guessed;
nuPlan records signal states only near the ego's route, so many frames carry none.

\paragraph{Cameras.} The four cameras sit at the positions and headings of the nuPlan camera rig and use the
resolution, camera order, and horizontal field of view of the real images, modelled as pinhole cameras.

\paragraph{What is drawn.} The renderer draws flat colours: the drivable area in grey, lane centrelines as thin
bars, vehicles as boxes 1.5\,m tall, and traffic lights in their state colour, on a black background. Kerbs are drawn in the background colour and so do
not appear.
\subsection{Translator}
\label{sec:supp:translator}
\paragraph{Architecture.}
$\Phi$ acts on the \nTokGrid{} image tokens of dimension \nTokDim{} and is residual,
$\Phi(E)=E+W_o\,\mathrm{Block}(E+P)$, where $P\in\mathbb{R}^{64\times256}$ is a learned position embedding and
$\mathrm{Block}$ is one pre-norm transformer layer with 4 attention heads, a feed-forward width of 1{,}024 and
no dropout. $P$ and the output projection $W_o$ (with its bias) are initialised to zero, so that $\Phi$ starts as the
identity. $\Phi^{-1}$ has the same architecture and its own weights; each has 0.87M parameters.

\paragraph{Losses.}
The squared norms in $\mathcal{L}_\text{reg}$ and $\mathcal{L}_\text{cyc}$ are means over the tokens and feature
dimensions. The sum over $\tau$ in $\mathcal{L}_\text{fun}$ runs over the teacher and the human token and is divided
by their number; the planner's output on the photo features is the target and receives no gradient. For the
scoring planner, $d$ is the mean $\ell_1$ distance between the per-proposal scores plus the mean
$\ell_1$ distance between corresponding proposals (position and heading). The losses are weighted
$\lambda_\text{cyc}=\nLamCyc$ and $\lambda_\text{fun}=\nLamFun$.

\paragraph{Data and training.}
$\Phi$ is fitted on the encoder and planner at the end of stage~1 (\nImgRes{}), with both kept frozen. The features
of all pairs are computed once and stored. The student's encoder applies GridMask \cite{chen2020gridmask}
(probability 0.7, ratio 0.5) during training, so in stage~3 $\Phi$ receives features of masked renders. We
therefore also store two GridMask draws of every render, and in each step the render side of a pair is the clean
feature or one of the two draws, chosen uniformly per sample; the photo side is always the clean feature. $\Phi$ and
$\Phi^{-1}$ are trained together with AdamW (learning rate $10^{-3}$, weight decay 0.01, cosine decay to zero) and
batches of 128 pairs for 40 epochs. Each seed of the student has its own translator, fitted with the same seed.

\subsection{Stage 3: adapting the planner}
\label{sec:supp:adapt}
Stage~3 starts from the stage-1 student at \nImgRes{}. The image encoder is frozen and the planner and
scorer are trained for \nStageThreeSteps{} simulator steps with $\beta=0$, learning rate $2\times10^{-5}$ after
2{,}000 warm-up steps, and otherwise the settings of stage~1. The translator is applied to the encoder features of
cell~\cell{a} both while the student drives and when the replay samples enter the loss, and the rollouts drive with
the human token, so the student visits its states with the inputs and the token it is deployed with. The stage-3
continuation without $\Phi$ keeps the rollouts of stage~1.

\section{Baseline reconstruction}
\label{sec:supp:baselines}
We re-implemented every baseline inside the student's architecture rather than running the original code, so that
the comparison in the main paper isolates the training signal. All baselines share the student's image encoder
(DINOv2 with register-token readout \cite{kirby2026registers}), its scoring planner (64 proposals and a learned
scorer), the input resolution (\nImgRes{}), the navtrain split and the paired renders of logged states used by our
translator. This section gives the configuration of each baseline used in the main-results table
(\cref{tab:supp:baseline-variants}) and the respects in which it differs from the original paper
(\cref{tab:supp:baseline-diff}).

\begin{table}[t]
  \centering
  \small
  \setlength{\tabcolsep}{3pt}
  \begin{tabular}{@{}lcc@{}}
    \toprule
    & \hugsim{} 345 & \navhard{} \\
    Variant & HD-Score $\uparrow$ & \epdms{} $\uparrow$ \\
    \midrule
    \multicolumn{3}{@{}l}{\emph{Scoring planner}} \\
    BC$^\ast$               & \nScBcHug & \nScBcNav \\
    Gigapixel-style$^\ast$             & \nScGpHug & \nScGpNav \\
    RAP-style$^\ast$                   & \nScRapHug & \nScRapNav \\
    \cite{kirby2026registers,rowe2026scaling}: DrivoR & \nPaperDrivorHug & \nPaperDrivorNav \\
    \cite{rowe2026scaling}: Gigapixel-DrivoR & \nPaperGpDrivorHug & \nPaperGpDrivorNav \\
    \cite{feng2025rap}: RAP-DINO$^\dagger$ & -- & \nPaperRapNav \\
    \midrule
    \multicolumn{3}{@{}l}{\emph{Regression planner (reference)}} \\
    BC                                  & \nBcHug & \nBcNav \\
    Gigapixel-style                     & \nGpHug & \nGpNav \\
    RAP-style                           & \nRapHug & \nRapNav \\
    \cite{rowe2026scaling}: DrivoR-Reg  & \nPaperDrivorReg & \nPaperDrivorRegNav \\
    \cite{rowe2026scaling}: Gigapixel-DrivoR-Reg & \nPaperGpDrivorReg & \nPaperGpDrivorRegNav \\
    \bottomrule
  \end{tabular}
  \caption{Variants of the baselines at \nImgRes{}, one seed each except the rows marked $^\ast$, which are the configurations of the
  main-results table and means over three seeds. $^\ast$: the configuration used in the main-results table. \hugsim: HD-Score averaged over the 345 scenarios. \navhard: official EPDMS. Rows citing a
  paper are quoted for reference; the differences from our setting are listed in
  \cref{tab:supp:baseline-diff}. $^\dagger$: a different architecture from the student (a frozen DINOv3-H+ encoder, $1024\times576$ input), not directly comparable.}
  \label{tab:supp:baseline-variants}
\end{table}

\paragraph{BC.}
BC trains the student on navtrain with the human trajectories as the only labels. The proposals are trained with a winner-takes-all loss on the human trajectory, and the
scorer with a binary cross-entropy on the PDM sub-scores of each proposal, computed on the fly against the navtrain
metric cache. We train with AdamW at $2\times10^{-4}$, weight decay 0.01, a linear warm-up over the
first 10\% of the steps and cosine decay to zero, for 20 epochs, the length of both alignment baselines.

\paragraph{Gigapixel-style transfer.}
We reproduce the three stages of \cite{rowe2026scaling}. (i) A sim-only student is trained by DAgger in our simulator
without human labels. (ii) Its scorer alone is then trained on navtrain against the PDM sub-scores, with everything
else frozen (20 epochs, with the optimiser and schedule of BC). (iii) In the encoder-adaptation stage, two copies of this student are made. The sim
copy is frozen and reads the render of a logged state; the student copy reads the photograph of the same state, and
only LoRA adapters in its image encoder are trained, with the planner and scorer frozen. The loss is the
L1 distance between corresponding proposals of the two copies, the distance between their predicted scores, and
$\lambda = 1$ times the mean squared distance between their scene tokens ($64 \times 256$); the sim copy's outputs
are detached and no human label is used. The encoder adaptation uses batch 64 and AdamW at $2\times10^{-4}$ with weight
decay 0.01 and runs for 20 epochs.

\paragraph{RAP-style transfer.}
We port the two alignment losses of \cite{feng2025rap} into the student. Re-renders of the logged navtrain states are
added to the human data with the human labels; since a re-render shows a navtrain state, the metric cache applies and
the scorer is trained on the re-renders as well. We also add the perturbed states with recovery labels and the
other-vehicle samples of \cite{feng2025rap}, used as in the official code (\cref{tab:supp:baseline-diff}). The spatial loss is the mean squared distance between the scene
tokens of a photograph and of its re-render, and the global loss is a domain classifier on the scene tokens behind a
gradient-reversal layer. Where the paper and the official code differ, we follow the code. We use $\lambda_s = 0.002$, the code's weight of 0.001 on the domain loss and its
reversal schedule $2/(1+e^{-10p})-1$, and the BC schedule for 20 epochs.

\paragraph{Comparison with the reported numbers.}
On \hugsim{}, the improvement of Gigapixel-style transfer over BC that \cite{rowe2026scaling} reports (\dPaperGpvsBc{}) is not
reproduced when BC is trained for as long as the encoder adaptation (\dScGpvsBc{}), and both of our models are below the
reported numbers (\cref{tab:supp:baseline-variants}); our BC is also below the reported DrivoR on navhard. For BC, the gap is likely due mainly to the
input resolution (\nImgRes{} against $1148\times672$ in the official setting);
the Gigapixel-style model uses the same resolution as the paper, but its self-play teacher and stage (i) budget
differ substantially (\cref{tab:supp:baseline-diff}), so its numbers are not directly comparable with the paper's.
We have not isolated which difference accounts for the gap. We compare with these re-implementations only inside
our controlled setting, and these results should not be read as an evaluation of the original methods in their own
settings.

\paragraph{Regression-planner versions.}
The lower block of \cref{tab:supp:baseline-variants} gives the same baselines with a regression planner that outputs
one trajectory without a scorer, the DrivoR-Reg variant of \cite{rowe2026scaling}. The recipes are those above,
reduced to one trajectory: BC is trained for 10 epochs, the Gigapixel-style encoder adaptation uses the L1
distance between the two copies' trajectories and the scene-token term, and RAP-style transfer uses the same
alignment losses. Both alignment baselines are trained for 20 epochs, as above.

\begin{table*}[t]
  \centering
  \small
  \begin{tabular}{@{}l p{0.36\linewidth} p{0.36\linewidth}@{}}
    \toprule
    Item & Original paper & Ours \\
    \midrule
    \multicolumn{3}{@{}l}{\emph{BC} \cite{kirby2026registers}} \\
    Input resolution & $1148\times672$ & \nImgRes{} \\
    \midrule
    \multicolumn{3}{@{}l}{\emph{Gigapixel-style} \cite{rowe2026scaling}} \\
    Self-play teacher & Self-play policy trained on nuPlan scenarios initialised from logs & An independently trained self-play policy that differs in many respects (simulator, scenarios, reward, observations); e.g.\ CARLA towns and nuPlan tiles with randomly spawned vehicles \\
    Stage (i) budget & 125\,M + 25\,M steps & 50\,M + 25\,M steps \\
    $\beta$ schedule in stage (i) & $1\to0$ linearly over the first 125\,M steps & $1\to0$ linearly over the first 4\,M steps \\
    Scorer in stage (i) & Not trained & Also trained on simulator sub-scores \\
    \midrule
    \multicolumn{3}{@{}l}{\emph{RAP-style} \cite{feng2025rap}} \\
    Input resolution & $1024\times576$ & \nImgRes{} \\
    Architecture & RAP-DINO (frozen DINOv3-H+ encoder) & Our student (DrivoR with DINOv2 ViT-S/14 and LoRA) \\
    Training data & 85\,k real--raster pairs, 8.5\,k perturbed states, 272\,k raster-only ego samples, 200\,k other-vehicle samples & 85\,k real--raster pairs, 8.5\,k perturbed states, 30\,k other-vehicle samples \\
    Alignment point & Per-patch features after the FPN neck & Scene tokens after the neck ($64\times256$) \\
    Domain classifier & BCE with \texttt{pos\_weight} & Plain BCE \\
    \bottomrule
  \end{tabular}
  \caption{Differences between our scoring-planner re-implementations and the original papers. We have not isolated
  which of these accounts for the gap to the reported numbers.}
  \label{tab:supp:baseline-diff}
\end{table*}

\section{Co-training vs.\ separately trained encoders}
\label{sec:supp:cross}
This section details the last paragraph of Sec.~\mainref{sec:exp:ablation} of the main paper.
The translator could also connect two models trained separately. We train BC and the sim-only student
independently, fit a translator from the sim-only encoder's features on renders to the BC encoder's features on
photographs of the same logged states, and run stage~3 from BC's planner, with samples of
cell~\cell{a} passing through the sim-only encoder and this translator. The translator's recipe, the length of
stage~3 and the ratio of simulator to real samples are those of co-training; what differs is the encoders and
the planner from which stage~3 starts. Both arms are trained without the token on cells~\cell{a} and~\cell{d}
only, the cells that BC and the sim-only student are trained on, so that the two arms see the same data; the
shared arm is thus the two-cell model of \cref{sec:supp:gap2cell} with $\Phi$, not the four-cell rows of
Table~\mainref{tab:main}.

\subsection{The translators}
\label{sec:supp:translator-cross}
We first compare the translators themselves (\cref{tab:supp:xtrans}), each fitted with the recipe of
Sec.~\mainref{sec:method:translator} for the same number of epochs. Separately trained encoders start from a much larger
gap: without a translator, the render features differ from the photo features by \nXtGapRegSep{} and
\nXtGapScSep{} times the variance of the photo features for the regression and the scoring planner, against
\nXtGapRegSh{} and \nXtGapScSh{} for the shared encoder. At the level of the features, fitting closes most of
this gap. For the regression planner, the share of photo-feature variance left unexplained is the same for both
translators (\nXtRsqRegSep{} against \nXtRsqRegSh{}); for the scoring planner, it remains about twice as large
for the cross translator (\nXtRsqScSep{} against \nXtRsqScSh{}). Cycle consistency on recovery states does not
separate the two translators for either planner. The two translators differ at the planner's output. The
trajectory that the planner predicts from translated features deviates from the one predicted from the photograph
by \nXtFunRegSep{}\,m against \nXtFunRegSh{}\,m (regression) and \nXtFunScSep{}\,m against \nXtFunScSh{}\,m
(scoring). Neither translator, however, moves the planner noticeably away from the human trajectory: the change
in distance to it is within a few centimetres for both planners (separate: \nXtHumRegSep{}\,m and
\nXtHumScSep{}\,m; shared: \nXtHumRegSh{}\,m and \nXtHumScSh{}\,m). The cross translator thus leads the planner
to trajectories that differ from those it predicts from the photograph, without making them clearly worse with
respect to human driving. For the regression planner, this difference appears only at the output, not in the
fit of the features.

\begin{table}[t]
  \centering
  \footnotesize
  \setlength{\tabcolsep}{3pt}
  \begin{tabular}{@{}lccccc@{}}
    \toprule
    Encoder & Gap $\downarrow$ & $1-R^2$ $\downarrow$ & Cycle ratio & Dev.\ [m] $\downarrow$ & Excess [m] $\downarrow$ \\
    \midrule
    \multicolumn{6}{@{}l}{\emph{Regression planner}} \\
    shared   & \textbf{\nXtGapRegSh} & \nXtRsqRegSh & 1.55 / 1.20 & \textbf{\nXtFunRegSh} & \textbf{\nXtHumRegSh} \\
    separate & \nXtGapRegSep & \textbf{\nXtRsqRegSep} & 1.71 / 1.19 & \nXtFunRegSep & \nXtHumRegSep \\
    \midrule
    \multicolumn{6}{@{}l}{\emph{Scoring planner}} \\
    shared   & \textbf{\nXtGapScSh} & \textbf{\nXtRsqScSh} & 1.55 / 1.32 & \textbf{\nXtFunScSh} & \textbf{\nXtHumScSh} \\
    separate & \nXtGapScSep & \nXtRsqScSep & 1.56 / 1.23 & \nXtFunScSep & \nXtHumScSep \\
    \bottomrule
  \end{tabular}
  \caption{The translator alone, fitted on top of the shared encoder of co-training or between separately
  trained encoders. Means over the validation pairs of logged states. Gap: $\|E_s-E_r\|^2$ before $\Phi$, divided by the variance of the photo features.
  $1-R^2$: $\|\Phi(E_s)-E_r\|^2$ divided by the variance of the photo features. Cycle ratio: median cycle error
  $\|\Phi^{-1}(\Phi(E))-E\|^2$ on recovery states of two sets of rollouts that no translator was fitted on (CARLA towns /
  nuPlan), divided by its median on the logged validation states. Dev.: ADE
  between the planner's trajectories from $\Phi(E_s)$ and from $E_r$, with the frozen planner on the photo side (for
  the separate arm, the BC planner). Excess: ADE to the human trajectory from $\Phi(E_s)$ minus that from $E_r$.}
  \label{tab:supp:xtrans}
\end{table}

\subsection{Driving}
\label{sec:supp:cross-drive}
We then drive with the two translators (\cref{tab:supp:cross}). On HUGSIM, the shared encoder is ahead for both
planners and in every seed: the separately trained encoders score \dXdReg{}\,$\pm$\,\dXdRegSe{} (regression) and
\dXdSc{}\,$\pm$\,\dXdScSe{} (scoring) below co-training, and no better than BC: \dXdRegvsBc{} for the
regression planner and \dXdScvsBc{}\,$\pm$\,\dXdScvsBcSe{} for the scoring planner, lower in every seed. The teacher's labels on rollout states improve closed-loop driving only through co-training. How the separate
arm loses depends on the planner. The regression planner collides more (\dXdRegNc{} NC) and drives much less
smoothly, with a comfort of \nXdComfRegSep{} against \nXdComfRegSh{} for co-training and \nXdComfRegBc{} for BC. The
scoring planner completes less of the route (\dXdScRc{} RC), with no consistent change in collisions or comfort.
Against the BC model it starts from, the separate arm collides less (\dXdScvsBcNc{} NC) but completes less of the
route (\dXdScvsBcRc{} RC) and drives less smoothly (comfort \dXdScvsBcComfort{}).

On navhard the two planners disagree. With the regression planner the separate arm is again below co-training
(\nXdNavRegSep{} against \nXdNavRegSh{} EPDMS), mainly because it leaves the drivable area more often in stage one
(DAC \nXdDacRegSep{} against \nXdDacRegSh{}). With the scoring planner it is above co-training in every seed
(\nXdNavScSep{} against \nXdNavScSh{}) and at the level of the BC models it starts from (\nScBcNav{}). It keeps to
the drivable area (stage-one DAC \nXdDacScSep{} against \nXdDacScSh{}) and drives more smoothly in stage two
(two-frame comfort \nXdTfcScSep{} against \nXdTfcScSh{}), but makes less progress (\nXdEpScSep{} against
\nXdEpScSh{}). The separate arm sees simulator labels only in stage~3, from a planner trained on human
logs alone, so it may stay closer to the human driving that navhard rewards. The weaker fit of the cross
translator (\cref{sec:supp:translator-cross}) may also contribute: with cells~\cell{a} and~\cell{d} only, the image domain is the
planner's only cue to the label source (\cref{sec:supp:gap2cell}), and translated features that stay further from
those of photographs may keep what the planner learns from the teacher on renders from reaching photographs. This comparison changes the encoders and the planner's initialisation together, so it
shows what co-training as a whole contributes, not the shared encoder alone.

\begin{table}[t]
  \centering
  \small
  \setlength{\tabcolsep}{2pt}
  \begin{tabular}{@{}llcccccc@{}}
    \toprule
    & & \multicolumn{4}{c}{\hugsim{} 345} & \multicolumn{2}{c}{\navhard} \\
    \cmidrule(lr){3-6}\cmidrule(lr){7-8}
    Planner & Encoders & HD & RC & NC & Comf. & \epdms{} & S2 \\
    \midrule
    Reg.    & BC       & \nXdRowRegBc \\
            & shared   & \nXdRowRegSh \\
            & separate & \nXdRowRegSep \\
    \midrule
    Scoring & BC       & \nXdRowScBc \\
            & shared   & \nXdRowScSh \\
            & separate & \nXdRowScSep \\
    \bottomrule
  \end{tabular}
  \caption{Driving with the translator on top of the shared encoder of co-training or between separately trained
  encoders. Both run stage~3 for \nStageThreeSteps{} steps with the same translator recipe, simulator-to-real ratio, no token and cells~\cell{a} and~\cell{d} only; BC is the starting point of the separate arm. Shared, separate and scoring BC: means
  over three seeds. \hugsim: HD-Score, route completion, no-collision and comfort,
  averaged over the 345 scenarios. \navhard: official EPDMS and the stage-2 score.}
  \label{tab:supp:cross}
\end{table}

\section{Additional results}
\label{sec:supp:results}

\subsection{navhard sub-scores of the scoring planner in both stages}
\label{sec:supp:scsub}
\Cref{tab:supp:scsub} lists, for the rows of Table~\mainref{tab:sub} of the main paper, all nine terms from which navhard
computes the score of each stage, for both stages. In the first stage, BC is ahead of the co-trained planners in progress,
comfort and lane keeping (\nSubOneBcLk{} against \nSubOneOursLk{} for our method) and level with them elsewhere; the official
EPDMS, which multiplies the two stages, nevertheless favours co-training, because of the second stage. There, our method avoids
collisions, stays in the drivable area, follows the driving direction and keeps its lane more often than BC
(\nSubTwoOursNc{}, \nSubTwoOursDac{}, \nSubTwoOursDdc{} and \nSubTwoOursLk{} against \nSubTwoBcNc{}, \nSubTwoBcDac{},
\nSubTwoBcDdc{} and \nSubTwoBcLk{}), and so does co-training without $\Phi$. BC keeps its lead in progress and comfort in the
second stage (\nSubTwoBcEp{} and \nSubTwoBcFc{} against \nSubTwoOursEp{} and \nSubTwoOursFc{}); traffic-light compliance and
history comfort hardly differ between the rows.

\begin{table*}[t]
  \centering
  \small
  \setlength{\tabcolsep}{4pt}
  \begin{tabular}{@{}lllccccccccccc@{}}
    \toprule
    & & & \multicolumn{4}{c}{Multipliers} & \multicolumn{5}{c}{Weighted terms} & & \\
    \cmidrule(lr){4-7}\cmidrule(lr){8-12}
    Method & Token & Stage & NC & DAC & DDC & TLC & TTC & EP & LK & HC & 2FC & Score & \epdms{} \\
    \midrule
    BC                   & --      & one & \nSubOneBc & \nScBcNav \\
                         &         & two & \nSubTwoBc & \\
    \addlinespace[2pt]
    Co-train.            & none    & one & \nSubOneUni & \nMUniNav \\
                         &         & two & \nSubTwoUni & \\
    \addlinespace[2pt]
    Co-train. + $\Phi$   & none    & one & \nSubOneUniT & \nMUniTNav \\
                         &         & two & \nSubTwoUniT & \\
    \addlinespace[2pt]
    Co-train.            & human   & one & \nSubOneTokHum & \nMTokNav \\
                         &         & two & \nSubTwoTokHum & \\
    \addlinespace[2pt]
                         & teacher & one & \nSubOneTokTch & \nSubTokTchNav \\
                         &         & two & \nSubTwoTokTch & \\
    \addlinespace[2pt]
    \method              & human   & one & \nSubOneOursHum & \nMOursNav \\
                         &         & two & \nSubTwoOursHum & \\
    \addlinespace[2pt]
                         & teacher & one & \nSubOneOursTch & \nPaceTchNav \\
                         &         & two & \nSubTwoOursTch & \\
    \bottomrule
  \end{tabular}
  \caption{navhard terms of both stages for the scoring planner after stage~3 (\nStageThreeSteps{} steps), rows as
  in Table~\mainref{tab:sub} of the main paper. NC, DAC, TTC, EP, 2FC as there; DDC: driving-direction compliance;
  TLC: traffic-light compliance; LK: lane keeping; HC: history comfort. The score of each stage multiplies the first
  four terms with a weighted mean of the other five; the official EPDMS averages the product of the two stage scores.
  Means over three seeds.}
  \label{tab:supp:scsub}
\end{table*}

\subsection{HUGSIM sub-scores of the translator effect}
\label{sec:supp:hugsub}
\Cref{tab:supp:hugsub} splits each HUGSIM $\Delta$ of Table~\mainref{tab:form} of the main paper into route
completion, collisions and drivable-area compliance. For the scoring planner, $\Phi$ raises route completion by the
same amount with and without the token, but reduces collisions only with it (Sec.~\mainref{sec:ana:form}).

\begin{table}[t]
  \centering
  \small
  \setlength{\tabcolsep}{4pt}
  \begin{tabular}{@{}llcccc@{}}
    \toprule
    Planner & Token & HD-Score & RC & NC & DAC \\
    \midrule
    Regression & --      & \dPfRegUni & \dHsRegUni \\
               & human   & \dPfRegHum & \dHsRegHum \\
               & teacher & \dPfRegTch & \dHsRegTch \\
    \midrule
    Scoring    & --      & \dPfScUni  & \dHsScUni \\
               & human   & \dPfScHum  & \dHsScHum \\
               & teacher & \dPfScTch  & \dHsScTch \\
    \bottomrule
  \end{tabular}
  \caption{Effect of $\Phi$ on HUGSIM HD-Score and its sub-scores (route completion, no collision, drivable-area
  compliance): stage~3 with $\Phi$ minus stage~3 without $\Phi$, \nStageThreeSteps{} steps, mean of the
  per-seed differences over three seeds. Rows as in Table~\mainref{tab:form} of the main paper.}
  \label{tab:supp:hugsub}
\end{table}

\subsection{HUGSIM examples of the translator effect}
\label{sec:supp:hugqual}
\Cref{fig:supp:hugqual} shows closed-loop HUGSIM episodes of two rows of Table~\mainref{tab:main} of the main paper,
both evaluated with the human token: co-training with the source token, whose stage~3 runs without $\Phi$, and our
method, whose stage~3 runs with it. Their difference is the human-token row of the scoring planner in
\cref{tab:supp:hugsub}. In \nQualWin{} scenarios, ours scores more than 0.3 higher HD-Score in each of
the three seeds; in \nQualLoss{}, more than 0.3 lower. Among the \nQualWin{}, we show, for each way in which the
planner without $\Phi$ fails, the scenario where it fails in this way in all three seeds, ours completes the route in
all three, and the mean gain is largest; among the \nQualLoss{}, the one with the largest mean loss. Episodes are
from seed~0.

Without $\Phi$, the planner passes a car standing to the right of its path without keeping clear of it and grazes
it~(a), stops behind a standing car and does not move again~(b), and keeps to the right where the route turns left and leaves the road~(c).
With $\Phi$, it keeps clear of the car~(a), passes the standing car on the left~(b) and makes the left turn~(c).
In~(d), ours passes a slower car ahead on the left without keeping clear of it and grazes it with its right side;
the planner without $\Phi$ stays behind that car.

\begin{figure*}[t]
\centering
\includegraphics[width=\textwidth]{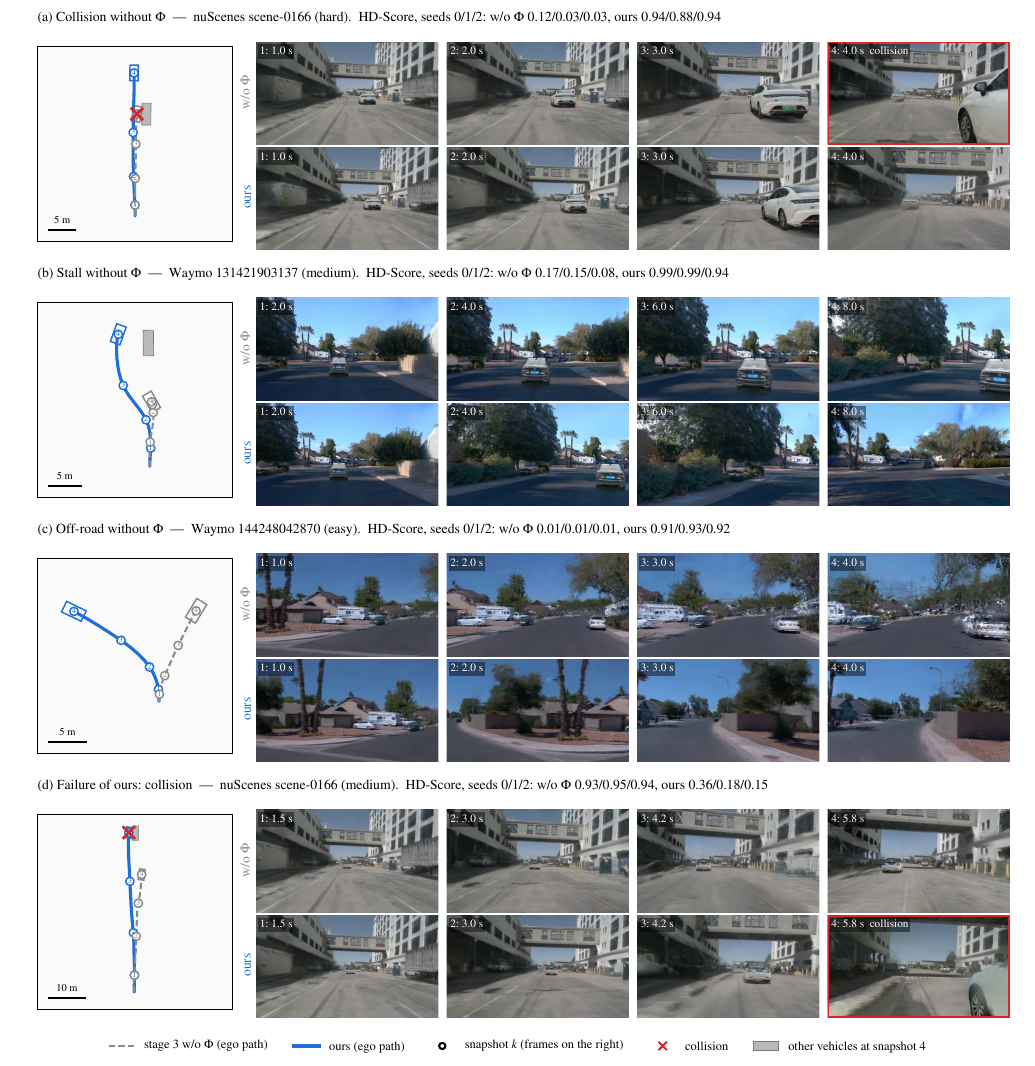}
\caption{HUGSIM episodes of stage~3 without $\Phi$ and with it (ours), scoring planner, human token, seed~0
(\cref{sec:supp:hugqual}). Left: ego paths up to the fourth snapshot, start heading up, other vehicles at that
snapshot. Right: front camera at the four snapshots; the last is the end of the failing episode, except in~(b),
where the planner without $\Phi$ stands still until the episode ends and the last snapshot is the time at which ours has
passed the car. The headers give the HD-Score of each seed. (a)--(c): the largest seed-consistent gains, one per way
in which the planner without $\Phi$ fails; (d): the largest seed-consistent loss.}
\label{fig:supp:hugqual}
\end{figure*}

\subsection{Pace and path of the teacher token}
\label{sec:supp:pace}
This section gives the procedure and the sub-scores behind the separation of pace and path in
Sec.~\mainref{sec:ana:pace} of the main paper. For every navhard scene, the same weights (our method, scoring
planner) are run twice on the same input, once with each token, and the trajectory selected by the scorer is
taken from each run. A hybrid keeps the path of one trajectory, the polyline it traces, and places the ego at each
time step at the arc length that the other trajectory reaches at that step. Where this arc length exceeds the
length of the path, the path is extended along its last segment; this was needed for at most 16\% of the samples.

\Cref{tab:supp:pace} lists the four combinations. Giving the teacher's path the human pace recovers
\nPaceShareNav{}\% of the gap between the two tokens (84, 68 and 77\% in the three seeds); giving the human path
the teacher's pace loses \nPaceShareNavRev{}\% of it (98, 102 and 90\%). Progress, comfort, time to collision and
collisions follow the pace. Drivable-area compliance falls with either the teacher's pace or the teacher's path, and
it is through this column that the path costs the remaining \dHybPathNav{} EPDMS.

Most of the navhard gap is therefore pace, which raises the question whether a reward could correct the
teacher's pace instead. The pace imposed here is not a fixed speed but the human token's pace in each scene;
a reward matching it would need a human reference for every scene, which the human labels already provide
through the token. Correcting the pace would also leave the \dHybPathNav{} EPDMS that the path costs and the
teacher's use of privileged state that the cameras do not see (Sec.~\mainref{sec:method:token}). We have not
trained a teacher with such a reward.

\begin{table}[t]
  \centering
  \small
  \setlength{\tabcolsep}{3pt}
  \begin{tabular}{@{}llcccccc@{}}
    \toprule
    Path & Pace & NC & DAC & TTC & EP & 2FC & EPDMS \\
    \midrule
    human   & human   & \nSubOursHum & \nPaceHumNav \\
    teacher & human   & \nSubHybTpHp & \nHybTpHpNav \\
    human   & teacher & \nSubHybHpTp & \nHybHpTpNav \\
    teacher & teacher & \nSubOursTch & \nPaceTchNav \\
    \bottomrule
  \end{tabular}
  \caption{navhard with the path of one token's trajectory and the pace of the other, for our method (same
  weights). The first and last rows are the human and teacher token of Table~\mainref{tab:sub} of the main paper.
  Sub-scores of the first stage; official EPDMS. Means over three seeds.}
  \label{tab:supp:pace}
\end{table}

\subsection{Generator and scorer under the teacher token}
\label{sec:supp:gensc}
This section gives the measurement behind the last paragraph of Sec.~\mainref{sec:ana:pace} of the main paper:
why the teacher token loses navhard only after stage~3 with $\Phi$. We compare the scoring planner without
$\Phi$ (stage~3 without $\Phi$, as in Table~\mainref{tab:form} of the main paper) and with $\Phi$ (our method), at the same step, over the three
seeds. The token enters the planner as a bias on the ego query, which seeds the proposals and is added again to
the scorer's input. For a fixed set of proposals, the token the scorer sees can therefore be changed on its own,
and we select with each combination of the token that generates the proposals and the token that scores them. The
pace of a trajectory is its arc length over the 4\,s horizon. Running the combination of the human (teacher) token
for both reproduces the navhard score of the human (teacher) token exactly.

\Cref{tab:supp:gensc} shows that the proposals of the teacher token are faster than those of the human token by
the same amount with and without $\Phi$. Without $\Phi$, either scorer selects among them trajectories close to the
human pace and navhard does not fall; with $\Phi$, both select faster ones. \Cref{tab:supp:gensc-set} looks inside the
set of the teacher token. With $\Phi$, about as many of its proposals are at the human pace as without $\Phi$, but the
selection takes one of them about half as often. Within a scene, the selection score falls much less with the
arc length, and so do the collision and drivable-area heads, while the progress head rises more. The PDM score of
the same proposals, computed by navsim for each of them, does not move towards the faster ones. The best proposal at the
human pace is not worse with $\Phi$ than without. On the proposals of the human token, the relation between the
selection score and the arc length hardly changes, so the selection of the deployed token keeps its pace.

With $\Phi$, stage~3 trains the scorer on translated renders of the student's rollouts, with targets computed in the
simulator. The change is consistent with the scorer carrying to photographs how the simulator judges fast
trajectories; we have not tested this directly. The per-scene PDM score does not contain the two-frame comfort of
EPDMS, the term through which the teacher's pace loses most (\cref{tab:supp:pace}), and is used here only to
compare the two models.

\begin{table}[t]
  \centering
  \small
  \setlength{\tabcolsep}{3pt}
  \begin{tabular}{@{}llcccc@{}}
    \toprule
    & & \multicolumn{2}{c}{w/o $\Phi$} & \multicolumn{2}{c}{with $\Phi$} \\
    \cmidrule(lr){3-4}\cmidrule(lr){5-6}
    Proposals & Scorer & EPDMS & Pace [m] & EPDMS & Pace [m] \\
    \midrule
    human   & human   & \nGsHh \\
    human   & teacher & \nGsHt \\
    teacher & human   & \nGsTh \\
    teacher & teacher & \nGsTt \\
    \midrule
    \multicolumn{2}{@{}l}{All, human / teacher} & \nGsPropL \\
    \bottomrule
  \end{tabular}
  \caption{navhard with the proposals of one token selected by the scorer with the same or the other token, same
  weights. Pace: arc length of the selected trajectory over 4\,s; last row: mean over all 64 proposals of each token. Official
  EPDMS; means over three seeds.}
  \label{tab:supp:gensc}
\end{table}

\begin{table}[t]
  \centering
  \small
  \begin{tabular}{@{}lcc@{}}
    \toprule
    Teacher-token proposals & w/o $\Phi$ & with $\Phi$ \\
    \midrule
    Pace rank of the selection (0: slowest)        & \nGsRankTt \\
    Proposals at the human pace (of 64)            & \nGsNSlow \\
    Selections at the human pace                   & \nGsPickSlow \\
    \midrule
    \multicolumn{3}{@{}l}{Rank correlation with the arc length} \\
    \quad Selection score                          & \nGsSpScore \\
    \quad PDM score                                & \nGsSpOracle \\
    \quad No collision                             & \nGsSpNoc \\
    \quad Drivable area                            & \nGsSpDac \\
    \quad Time to collision                        & \nGsSpTtc \\
    \quad Progress                                 & \nGsSpEp \\
    \quad Comfort                                  & \nGsSpComfort \\
    \quad Selection score, human-token proposals   & \nGsSpScoreHum \\
    \midrule
    PDM score of the selection                     & \nGsOrTt \\
    PDM score, best proposal at the human pace     & \nGsOrSlow \\
    \bottomrule
  \end{tabular}
  \caption{Inside the proposal set of the teacher token, scored by the teacher token. At the human pace: arc length
  at most 1\,m above that of the human token's selection in the same scene. Rank correlations (Spearman) over
  the 64 proposals of a scene, averaged over scenes; heads: predicted probabilities of the scorer. PDM score: navsim's
  per-scene score of each proposal. Means over three seeds.}
  \label{tab:supp:gensc-set}
\end{table}

\subsection{Co-training without the token on two cells}
\label{sec:supp:gap2cell}
The models without the token in the main paper are trained on all four cells, as those with it. Trained instead on
cells~\cell{a} and~\cell{d} only, in stages~1 and~3, the planner sees teacher labels only on renders and human
labels only on photographs, so that the image domain is the only cue to the label source.
\Cref{tab:supp:gap2cell} repeats Table~\mainref{tab:gap} of the main paper for this model. It selects trajectories
\nGsAdUni{}\,m apart from a photograph and a render of the same state, its scorer ranks the proposals almost
independently on the two domains (Spearman \nGsAdUniRho{}), and on renders it drives closer to the teacher's
trajectory than to the human's (\nGsAdUniTchRender{} against \nGsAdUniHumRender{}\,m). $\Phi$ narrows the gap mainly
by moving the trajectories on photographs away from the human one. On \hugsim{} this model scores \nAdUniHug{}
without and \nAdUniTHug{} with $\Phi$, and on \navhard{} \nAdUniNav{} and \nAdUniTNav{} EPDMS.

\begin{table}[t]
  \centering
  \small
  \setlength{\tabcolsep}{3pt}
  \begin{tabular}{@{}lcc@{}}
    \toprule
    & w/o $\Phi$ & w/ $\Phi$ \\
    \midrule
    Photo vs.\ render [m] $\downarrow$  & \nGsAdUni & \nGsAdUniT \\
    Scorer rank corr.\ $\uparrow$       & \nGsAdUniRho & \nGsAdUniTRho \\
    To human traj., photo [m]           & \nGsAdUniHumPhoto & \nGsAdUniTHumPhoto \\
    To human traj., render [m]          & \nGsAdUniHumRender & \nGsAdUniTHumRender \\
    To teacher traj., photo [m]         & \nGsAdUniTchPhoto & \nGsAdUniTTchPhoto \\
    To teacher traj., render [m]        & \nGsAdUniTchRender & \nGsAdUniTTchRender \\
    \bottomrule
  \end{tabular}
  \caption{Photographs vs.\ renders of the same logged validation states for the scoring planner
  co-trained without the token on cells~\cell{a} and~\cell{d} only, after stage~3; rows as in
  Table~\mainref{tab:gap} of the main paper, plus the distance to the teacher's trajectory. Means over three seeds.}
  \label{tab:supp:gap2cell}
\end{table}

\subsection{Random states for the gap figure}
\label{sec:supp:gapex}
The four states of Fig.~\mainref{fig:gap} of the main paper are chosen so that the differences are visible.
\Cref{fig:supp:gap1,fig:supp:gap2} show states drawn at random from the validation pairs on which the human drives at least 12\,m in 4\,s, in the same layout, but each state is drawn at its own scale (5\,m bar in its first panel), so lengths are comparable within a state but not across states.
Over these pairs, the teacher token on the photograph lengthens the 4-s trajectory of the token planner by
\nGapExArcSwap{}\,m without $\Phi$ (longer in \nGapExArcSwapPos\% of the pairs) and by \nGapExArcSwapT{}\,m with
$\Phi$ (\nGapExArcSwapTPos\%). Among the states shown, the teacher token with $\Phi$ leads to
the longer trajectory in all but one.

\begin{figure*}[t]
\centering
\includegraphics[width=\textwidth]{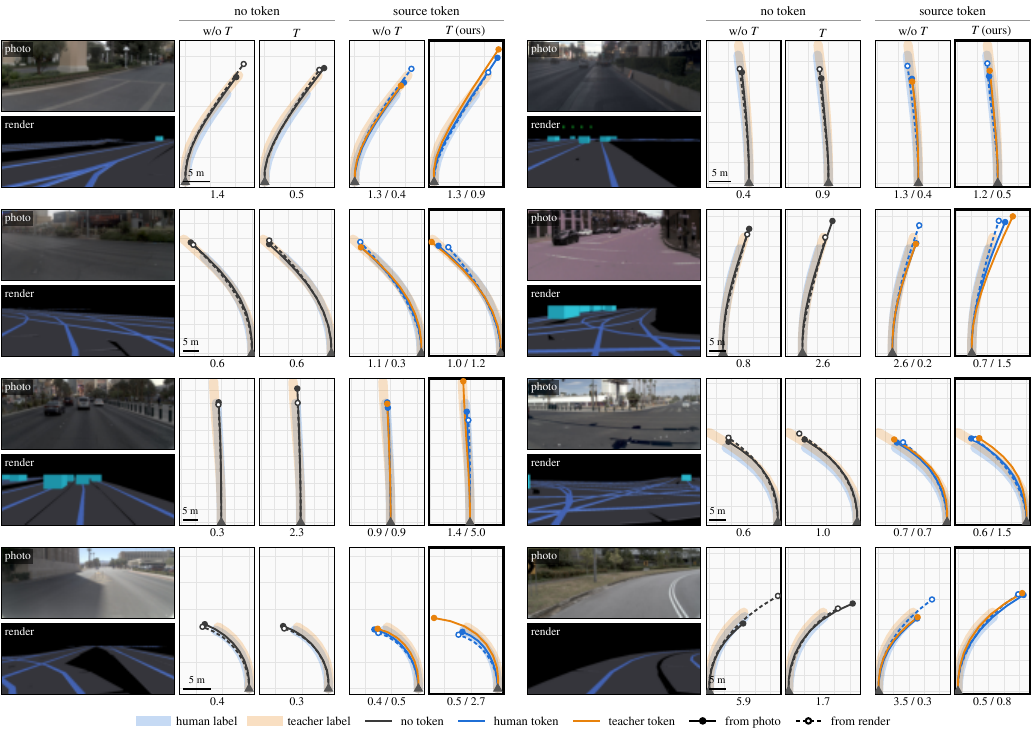}
\caption{Logged validation states drawn at random (1 of 2; \cref{sec:supp:gapex}). Layout, colours and the numbers
below the panels as in Fig.~\mainref{fig:gap} of the main paper; each state at its own scale (5\,m bar in its first panel).}
\label{fig:supp:gap1}
\end{figure*}

\begin{table*}[t]
  \centering
  \small
  \setlength{\tabcolsep}{4pt}
  \begin{tabular}{@{}llcccccccc@{}}
    \toprule
    & & \multicolumn{4}{c}{Scoring planner} & \multicolumn{4}{c@{}}{Regression planner} \\
    \cmidrule(lr){3-6}\cmidrule(l){7-10}
    Planner & Token & Compl. & Coll. & Off & Score & Compl. & Coll. & Off & Score \\
    \midrule
    Sim-only student             & --      & 85.6 &  6.6 & 17.7 & 61.2 & 97.2 & 12.7 &  9.9 & 74.6 \\
    Co-training, no token        & --      & 85.4 &  6.1 & 18.8 & 60.5 & 96.2 & 12.0 & 10.1 & 74.1 \\
    \quad stage~3 without $\Phi$ & --      &      &      &      &      & 96.0 & 13.2 & 11.3 & 71.5 \\
    \quad stage~3 with $\Phi$    & --      &      &      &      &      & 92.5 & 13.4 & 11.7 & 67.5 \\
    Co-training, source token    & human   & 83.3 & 11.0 & 19.1 & 53.2 & 86.1 & 15.8 & 20.9 & 49.4 \\
                                 & teacher & 86.6 &  6.4 & 16.9 & 63.3 & 95.5 & 14.1 & 12.3 & 69.0 \\
    \quad stage~3 without $\Phi$ & human   & 82.3 & 11.8 & 20.3 & 50.1 & 89.7 & 16.5 & 18.8 & 54.4 \\
                                 & teacher & 82.8 &  6.8 & 17.6 & 58.4 & 96.3 & 10.4 & 10.3 & 75.7 \\
    \method{}                    & human   & 80.0 & 11.3 & 19.3 & 49.4 & 80.2 & 15.5 & 23.7 & 41.0 \\
                                 & teacher & 82.8 &  8.9 & 18.8 & 55.1 & 94.4 & 14.4 &  9.4 & 70.6 \\
    \midrule
    Self-play teacher            & --      & 97.2 &  3.5 &  4.5 & 89.2 & 97.2 &  3.5 &  4.5 & 89.2 \\
    \bottomrule
  \end{tabular}
  \caption{Closed loop in the simulator (\%; 575 student vehicles; Compl.\ = completion, Coll.\ = collision,
  Off = off-road; blank: not reported; the self-play teacher is the same in both halves).}
  \label{tab:supp:simloop}
\end{table*}

\begin{figure*}[t]
\centering
\includegraphics[width=\textwidth]{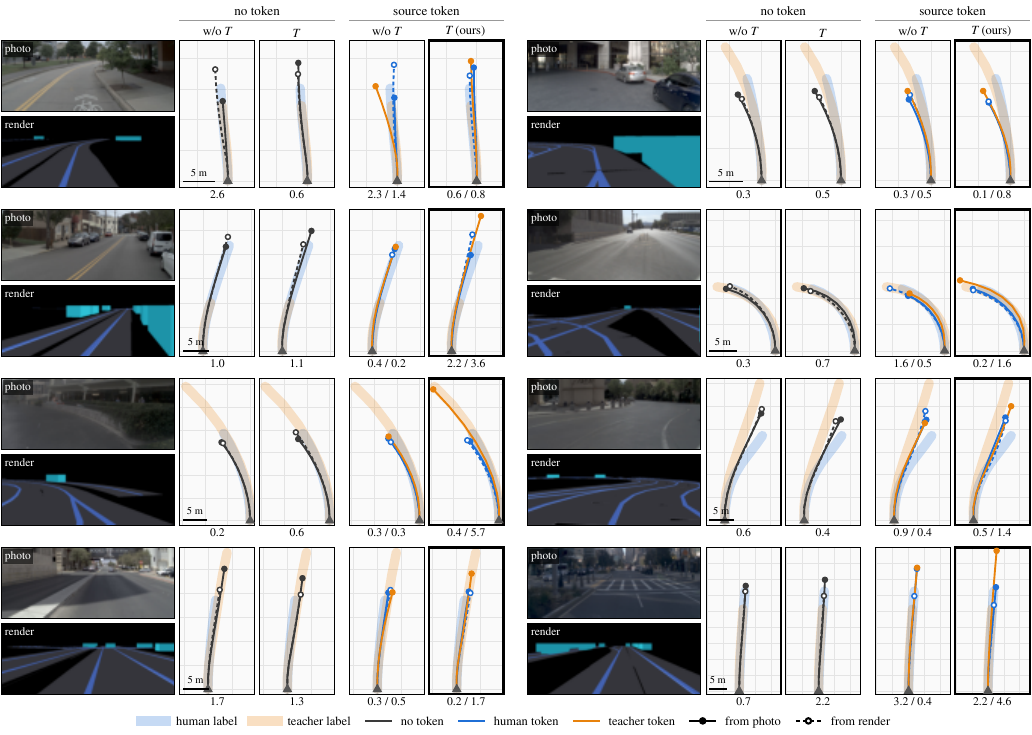}
\caption{Logged validation states drawn at random (2 of 2; \cref{sec:supp:gapex}).}
\label{fig:supp:gap2}
\end{figure*}

\section{Closed-loop driving in the simulator}
\label{sec:supp:simloop}
We also drive the students in closed loop in our simulator, on the \nTeacherTowns{} towns and \nDaggerTiles{}
nuPlan tiles of the DAgger rollouts with three traffic draws each: 575 vehicles are driven by the student, the
others by the teacher, for 90\,s. A vehicle completes its route when its centre comes within 12\,m of the goal, and
the score is completion minus collision minus off-road rate \cite{rowe2026scaling}. All planners drive the same
vehicles, so differences are paired; we give them with standard errors over vehicles, clustered by scene and
draw because vehicles in a scene interact \cite{miller2024errorbars}. Each row evaluates one
checkpoint, so these errors do not include the variation across seeds of the main results.

Co-training costs little closed-loop skill in the simulator: without a token, the co-trained planners score
within one standard error of the sim-only student, and with the teacher token the scoring planner does too,
while the regression planner is $5.6\pm2.8$ lower (\cref{tab:supp:simloop}).
The human token drives worse, strongly so for the regression planner ($-25.2\pm3.8$ relative to the sim-only
student) and much less so for the scoring planner, and the two losses differ in kind. The regression planner
loses mostly route completion and leaves the road more often: its human mode is trained only on human targets
(Sec.~\mainref{sec:method:token}), so the recovery learned from the teacher stays with the teacher token. The
scorer's targets do not depend on the source, and the scoring planner loses less on these two counts; the
largest part of its loss is in collisions with other vehicles. With the human token it drives slower than with
the teacher token, while the other vehicles in the simulator are driven by the teacher at its faster pace or by
students with the same token, and the added collisions include human-token vehicles hit from behind while
following their route. We attribute this part of the loss to a mismatch in pace: the token keeps the human pace
(Sec.~\mainref{sec:ana:pace}), which the surrounding traffic does not share, rather than to a loss of the
teacher's skill.
Adding $\Phi$ in stage~3 changes the scoring planner's score little ($-0.7\pm3.0$ and $-3.3\pm3.1$ for
the human and teacher tokens) but lowers the regression planner's ($-13.4\pm3.6$ and $-5.0\pm2.7$). The self-play
teacher, which drives from the simulator state, scores 89.2. We read the simulator score as a check, not as the
measure of transfer.

\fi
\end{document}